\documentclass[lettersize,journal]{IEEEtran}

\usepackage{booktabs}
\usepackage{multirow}
\usepackage{graphicx}
\usepackage{float} 
\usepackage{amsmath}
\usepackage{amssymb}
\usepackage{bm}
\usepackage{mathtools}
\usepackage{tabularx}
\usepackage{arydshln}
\usepackage{placeins}
\usepackage{hyperref}
\usepackage{orcidlink}
\usepackage{etoolbox}

\usepackage{amsthm}
\newtheorem{proposition}{Proposition}
\usepackage{algorithm}
\usepackage{algpseudocode}

\usepackage{array}
\usepackage[caption=false,font=normalsize,labelfont=sf,textfont=sf]{subfig}
\usepackage{textcomp}
\usepackage{stfloats}
\usepackage{url}
\usepackage{balance}

\usepackage{xcolor}
\usepackage[normalem]{ulem}
\newcommand{\rev}[1]{#1}
\newcommand{\rrev}[1]{#1}
\newcommand{\rdel}[1]{}
\graphicspath{{./}}

\title{CogScheduler: Agentic LLM-in-the-Loop Multi-UAV Scheduling for Critical Infrastructure Protection in Wildfires}

\author{Zhicong~Sun~\orcidlink{0000-0003-0087-1810},
        Jacqueline~T.Y.~Lo~\orcidlink{0000-0002-6631-4294},
        and~Jinxing~Hu~\orcidlink{0000-0001-8318-7373}%
\thanks{This work was supported by the National Key Research and Development Program of China under Grant 2019YFC0810704, by the Shenzhen Science and Technology Program under Grant KCXFZ202002011007040, and by the Research Grants Council of Hong Kong under Grant PolyU25203623.}%
\thanks{Zhicong Sun was with The Hong Kong Polytechnic University, Hong Kong SAR, China.
He is now with Nanyang Technological University, Singapore
(e-mail: \url{zhicong.sun@ntu.edu.sg}; \url{zhicong.sun@connect.polyu.hk}).}%
\thanks{Jacqueline T.Y. Lo is with The Hong Kong Polytechnic University, 11 Yuk Choi Road, Hung Hom, Hong Kong SAR, China
(e-mail: \url{jacqueline.lo@polyu.edu.hk}).}%
\thanks{Jinxing Hu is with the Shenzhen Institutes of Advanced Technology, Chinese Academy of Sciences, Shenzhen 518055, China
(e-mail: \url{jinxing.hu@siat.ac.cn}).}%
\thanks{Jacqueline T.Y. Lo and Jinxing Hu are the corresponding authors.}%
\thanks{\copyright\ 2026 IEEE. Personal use of this material is permitted. Permission from IEEE must be obtained for all other uses, in any current or future media, including reprinting/republishing this material for advertising or promotional purposes, creating new collective works, for resale or redistribution to servers or lists, or reuse of any copyrighted component of this work in other works.}%
}

\begin{document}

\maketitle

\begin{abstract}
  \rev{Multi-UAV wildfire suppression at the wildland-urban interface demands context-aware protection of critical infrastructure under dynamic, multi-front threats.
  Optimization-driven and learning-based schedulers rely on numerical objectives and cannot interpret wildfire-event semantics, a limitation we term \emph{cognitive rigidity}.
  Current LLM-augmented UAV systems, while capable of semantic reasoning, are mostly open-loop and lack structured interfaces between reasoning and execution.
  We propose CogScheduler, a neuro-symbolic framework coupling an LLM-in-the-loop agent and a mathematical scheduler within a closed-loop Perceive--Think--Act--Reflect cycle.
  Upon cognitive triggers, a commander UAV encodes fleet observations of emergent wildfire events and infrastructure relations into a Semantic-Topo-Metric Representation (STMR).
  Using STMR, the LLM prioritizes an event and selects UAVs for assignment.
  Its outputs are converted into bounded utility modulation rather than direct motion commands.
  The mathematical planner uses the modulated utility to compute paths under kinematic and capacity constraints.
  At each re-trigger, scene updates and short-term memory enable reassessment and correction.
  Experiments across varying spread rates and 14 LLM backbones show substantial improvements in critical fire coverage and critical fire containment over the baseline, with no trigger-free regression.
  Ablations validate STMR, feedback, and bounded modulation.
  Code is available at \url{https://zhicongsun.github.io/cogscheduler}.}

  \rev{\textit{Note to Practitioners}\textemdash{}This paper addresses the problem of coordinating
drone teams for wildfire suppression near residential and
industrial areas. Current drone scheduling systems assign
tasks based on numerical scores and cannot recognize that
a small wind-driven fire approaching a hospital may demand
higher priority than a larger fire in open terrain.
CogScheduler adds a cognitive layer on top of an existing
drone scheduler. A commander drone monitors the scene and
queries a large language model upon detecting an emergency
to determine which fires to prioritize and which drones to
redirect. The language model only adjusts task priorities
within guaranteed bounds, so all physical constraints
remain enforced. Compared with conventional numerical
scheduling, this approach substantially improves the
protection of critical facilities. Because the commander
drone exchanges only a fixed, structured summary with the
language model, the model can be replaced without
reworking the scheduler, so practitioners are not locked
into a single vendor. Several limitations should be noted. The
evaluation uses grid-based simulations rather than
physical drone platforms, and language model queries
require cloud access, with round trips that took up to
roughly eighty seconds in our tests. The drone team keeps
operating on its current priorities while a query is
outstanding, but a reply that arrives this late is of
limited use in a fast-moving fire.
Feeding incomplete scene information to the model can
produce counterproductive results. Future work should
address field deployment, latency reduction through
on-device models, and integration with operational fire
management systems. Beyond suppression, the approach of
using a language model to reprioritize drone tasks may
also apply to post-fire investigation, coordinated
firefighting with ground crews, and post-disaster search
and rescue, though each application requires
domain-specific validation.}
\end{abstract}


\section{Introduction}
\label{sec:intro}
\IEEEPARstart{T}{he} increasing frequency and severity of wildfires at the Wildland-Urban Interface (WUI), where vegetation intermingles with residential and industrial infrastructure, have created an urgent need for intelligent, autonomous suppression systems~\cite{sadrabadi2025conceptual, akhloufi2021unmanned}. 
WUI fires are particularly challenging because they frequently develop into multi-front events. Strong winds can loft burning debris across large distances to ignite secondary fires far ahead of the primary flame front~\cite{koo2010firebrands, fernandez2017wildland}, and combined with lightning strikes and infrastructure failures, these mechanisms produce spatially non-contiguous ignition patterns that overwhelm statically planned suppression
resources~\cite{cardoso2025systematic}. 
Multi-UAV swarms offer a promising platform for rapid fire monitoring and suppression in such scenarios~\cite{harikumar2018multi, john2025resource}, and have attracted growing research interest in autonomous scheduling and coordination.

A range of multi-UAV scheduling methods have been developed, including optimization-driven approaches such as vehicle routing variants~\cite{zeng2025uav}, auction-based mechanisms~\cite{yang2025auction}, and probabilistic graph-based scheduling~\cite{chen2024soscheduler}, as well as learning-based approaches such as distributed deep reinforcement
learning~\cite{haksar2018distributed} and cooperative
exploration~\cite{zhao2025adaptive}.
Despite their methodological differences, many of these frameworks share a common limitation. Their scheduling decisions largely rely on numerical objectives such as coverage maximization or uncertainty reduction, and typically lack mechanisms to interpret the semantic context of wildfire events.
We term this limitation \emph{cognitive rigidity}.
To illustrate, consider a scenario motivated by real WUI incidents~\cite{bedi2023wildfire} where a small, wind-driven fire is rapidly approaching a hospital from the upwind direction, while a large but wind-neutral fire burns at a comparable distance.
A numerically optimal scheduler, attracted by the larger fire's higher uncertainty signal, would likely allocate resources to the tactically inferior target. 
In contrast, a human expert would prioritize the hospital-bound fire, leveraging common-sense reasoning about wind dynamics, infrastructure criticality, and spatial topology that numerical objectives alone struggle to capture.

Large language models (LLMs) have been used to embed semantic reasoning into robotic systems~\cite{javaid2024large, tian2025uavs}, spanning human-swarm teaming~\cite{ji2024llm}, multi-robot task planning~\cite{zhu2024dexter}, UAV data collection and wildfire monitoring~\cite{emami2025llm, emami2026frsicl}, and LLM-guided drone scheduling~\cite{zhou2025llm}. Most such systems are single-shot or open-loop, and cannot re-assess a plan once the environment changes. Deploying them in safety-critical loops also raises concerns about hallucination and the absence of formal guarantees~\cite{aghzal2024evaluating, wang2025enhanced}. The neuro-symbolic paradigm~\cite{colelough2024neuro, cai2025neusis} decouples neural reasoning from symbolic execution, but designing a representation that is at once interpretable to the LLM and safe for UAV execution remains open.

To address these limitations, we propose \emph{CogScheduler}, a neuro-symbolic framework that augments multi-UAV scheduling with an LLM-in-the-Loop cognitive agent for critical infrastructure protection in wildfires. 
CogScheduler employs a hierarchical architecture
consisting of tactical UAVs and a strategic Cognitive Commander UAV (CC-UAV). 
Tactical UAVs perform local sensing and utility-driven path
planning, while the CC-UAV, triggered by emergency wildfire events, invokes an LLM to perform scene-level semantic reasoning and guide fleet-wide prioritization, thereby augmenting the swarm's cognitive capability beyond what numerical objectives alone can provide.
\rev{Drawing inspiration from Endsley's situation awareness
model~\cite{endsley2017toward} and the OODA loop~\cite{boyd2018discourse}, we use a Perceive--Think--Act--Reflect (P-T-A-R) cycle as an organizing scaffold for event-driven re-triggering and short-term memory. The cycle pattern itself is well established; the methodological content is the interface and the safety constraint that instantiate it.}
To bridge the LLM and the mathematical scheduler, we propose a Semantic-Topo-Metric Representation (STMR) that encodes environmental states into a structured format interpretable to the LLM. The LLM's outputs are translated into bounded utility modulations, ensuring that all kinematic and capacity constraints remain enforced by the mathematical scheduler.

Our contributions are summarized as follows:
\begin{enumerate}
    \item A neuro-symbolic architecture in which a CC-UAV performs
    event-triggered LLM reasoning while tactical UAVs execute a
    mathematical scheduler. The LLM never emits kinematic commands;
    all motion and capacity constraints remain enforced by the
    scheduler.

    \item A schema-constrained interface between the LLM and the
    scheduler, within which STMR is the typed representation of
    emergent incidents: every quantity crossing the interface in
    either direction is explicitly typed, bounded, and defined in the
    scheduler's state space. The returned values drive a multiplicative
    utility modulation whose amplification ratio is bounded
    \emph{a priori} by a known constant $C_{\max}$, independently of
    the run-time scale of the base utility
    (Proposition~\ref{prop:bounded}).

    \item Event-driven re-triggering with a decision--outcome short-term
    memory, so that the cognitive layer can revise an earlier priority
    as the fire field evolves rather than committing to a single
    open-loop plan.
\end{enumerate}

\rev{We evaluate these mechanisms on a WUI benchmark built on the SOScheduler
simulation platform~\cite{chen2024soscheduler}. Against that backbone,
CogScheduler improves critical fire coverage by up to $51.1\%$ and reduces
critical fire expansion by $35.2\%$. The advantage is not tied to a particular
reasoning model, holding for 10 of the 14 LLM backbones we evaluate across six
model families. The system also remains behaviorally identical to the backbone
whenever no cognitive trigger fires.}

\rdel{The remainder of this paper is organized as follows.
Section~\ref{sec:related} reviews related work on multi-UAV wildfire scheduling
and on LLM-augmented robotic systems. Section~\ref{sec:formulation} formalizes
the environment, the fleet, and the cognitive modulation problem.
Section~\ref{sec:methodology} presents the framework.
Section~\ref{sec:experiments} reports the experimental evaluation,
Section~\ref{sec:discussion} discusses generalizability and limitations, and
Section~\ref{sec:conclusions} concludes.}

\section{Related Work}
\label{sec:related}
\subsection{Multi-UAV Wildfire Monitoring and Suppression}
Traditional wildfire sensing relies on satellites and fixed ground sensors~\cite{singh2025active}. These modalities are limited by the coarse resolution and smoke occlusion of satellites, and the topographical blind spots and fire vulnerability of fixed nodes.
To overcome the bottlenecks, UAVs have emerged as a compelling solution, driven by their controlled mobility, rapid deployment capabilities, and accessibility to hazardous terrains~\cite{sadrabadi2025conceptual, akhloufi2021unmanned, emami2026frsicl}.
Typically, UAVs are equipped with visual and thermal sensors for active fire monitoring, capturing fine-grained multimodal data in real-time~\cite{bailon2020wildfire, phan2008cooperative}. 
Driven by rapid advances in deep learning, such UAV-based monitoring has significantly improved the early detection and enhanced the safety of suppression missions~\cite{chen2022wildland,duangsuwan2023accuracy,muksimova2024revolutionizing,qiao2024early,li2026real,pesonen2025detecting}.

Beyond perception, a critical challenge in multi-UAV wildfire missions lies in the scheduling of sensing and suppression operations.
One line of research formulates this as optimization problems, employing vehicle routing variants, genetic algorithms~\cite{zeng2025uav}, auction-based mechanisms~\cite{yang2025auction, duan2019hybrid}, bio-inspired formation control~\cite{harikumar2018multi}, and decentralized sequential planners~\cite{john2025resource}.
Along this line, SOScheduler~\cite{chen2024soscheduler} proposed a spatiotemporal confidence-aware assessment model that jointly balances monitoring and suppression through probabilistic graph-based scheduling, achieving strong numerical efficiency and scalability.
However, these optimization-driven methods generally assume fixed task priorities and predefined utility structures.
Another line of research explores learning-based scheduling.
Haksar and Schwager~\cite{haksar2018distributed} introduced a distributed deep reinforcement learning (DRL) framework for multi-UAV fire suppression, in which each UAV independently learns a policy from local uncertainty maps, enabling decentralized real-time adaptation. 
Beyond wildfire suppression, DRL-based scheduling has also been investigated in broader multi-UAV contexts, including hierarchical task allocation~\cite{mao2024dl}, event-triggered graph-based reassignment~\cite{yu2025multi}, entropy-guided cooperative exploration~\cite{zhao2025adaptive}, and attention-based scalable coordination~\cite{mu2025attention}.
While effective in their respective domains, these learning-based methods remain bound to reward functions defined over numerical state features.

Both families therefore exhibit the cognitive rigidity of Section~\ref{sec:intro}\rdel{: decisions are governed solely by numerical state, discarding the semantic content of wildfire events}. Reparameterizing \rdel{existing}\rrev{their} objectives does not resolve \rdel{this}\rrev{it}, since \rdel{it}\rrev{this} requires a mechanism for semantic reasoning over events.

\subsection{LLM-Augmented and Neuro-Symbolic Approaches for Robotic Systems}
The emergence of LLMs has driven growing interest in agentic systems capable of high-level reasoning in robotics~\cite{javaid2024large, tian2025uavs}. Their strong natural language understanding and in-context learning capabilities~\cite{emami2026frsicl} offer a promising path toward overcoming the cognitive rigidity identified above.

In single-agent settings, LLMs have been used as heuristic guides for path search~\cite{meng2024llm, xiao2024llm} and for incorporating human knowledge into wildfire search
trajectories~\cite{chang2024iteratively}. 
For multi-agent coordination, LLM-based frameworks have addressed human-swarm teaming~\cite{ji2024llm}, dynamic multi-robot task planning~\cite{zhu2024dexter}, drone swarm choreography~\cite{schuck2025swarmgpt}, and multimodal UAV swarm firefighting~\cite{ping2025multimodal}.
More recently, LLMs have been applied to UAV scheduling. Emami et al.~\cite{emami2025llm} proposed an in-context learning framework for UAV-assisted data collection with rule-based safety verification, later extended to wildfire monitoring~\cite{emami2026frsicl}. LLM-QL~\cite{zhou2025llm} combined LLMs with Q-learning for drone scheduling, and AdaptFly~\cite{chen2026adaptfly} introduced prompt-guided test-time adaptation for UAV networks.

Despite this progress, these systems share two limitations. First, they predominantly employ single-shot or open-loop invocations, lacking a mechanism for the LLM to re-assess its decisions when execution fails or the environment changes, which is fragile under non-stationary wildfire dynamics. Second, few provide a structured interface to the downstream executor, so the coupling between reasoning and control tends to be either too loose to be effective or too tight to be safe~\cite{aghzal2024evaluating, wang2025enhanced}. The neuro-symbolic paradigm~\cite{colelough2024neuro, cai2025neusis} separates neural reasoning from symbolic execution, but existing instantiations target single-UAV perception rather than multi-UAV scheduling or closed-loop adaptation.

CogScheduler addresses both gaps through a neuro-symbolic architecture in which an LLM serves as a bounded high-level reasoner within a closed-loop cognitive cycle, communicating with the mathematical scheduler across a \rev{schema-constrained interface whose incident representation, STMR, is} both interpretable to the LLM and grounded in the scheduler's state space.

\section{Preliminaries and Problem Formulation}
\label{sec:formulation}
This section formalizes the WUI wildfire environment, the multi-UAV fleet model, and the cognitive modulation problem that CogScheduler addresses.

\subsection{Modeling}
\label{subsec:model}
\subsubsection{Environment Model}
\label{subsubsec:env_model}
The environment is modeled as a discretized 2D terrain $\mathcal{G}$ of $D \times D$ cells. Each cell $i \in \mathcal{G}$ has a latent wildfire state $x_{t,i} \in \{H, F, B\}$ (healthy, on-fire, burnt) that evolves stochastically over discrete planning steps $t = 0, 1, \dots, T$.
Fire propagation follows a stochastic cellular automaton (SCA) model~\cite{alexandridis2008cellular, drossel1992self}.
\rev{More recent simulators refine this family with real-burn calibration~\cite{kim2025fire}, differentiable formulations that permit gradient-based parameter estimation~\cite{xia2025pytorchfire}, and explicit fire-spotting mechanisms~\cite{lopez2024fire}. We retain the minimal stochastic formulation below because the contribution of this work lies in the scheduling and cognitive layers rather than in fire-behavior fidelity. The framework interacts with the propagation model only through the stochastic state transitions it induces on the discretized grid, so substituting one of the above models would be confined to the transition kernel and the corresponding belief-prediction model rather than the scheduling objective or the cognitive interface. We have not attempted such a substitution and leave it to future work.}
Each healthy cell $i$ may ignite based on the states of its neighbors. Under the \emph{independent ignition assumption}~\cite{drossel1992self}, each burning neighbor independently attempts to ignite cell $i$ with base probability $\alpha \in (0,1)$. 
The transition probability for each cell is given by:
\begin{equation}
P(x_{t+1,i} = F \mid x_{t,i} = H) = 1 - (1 - \alpha)^{n},
\label{eq:fire_spread_iso}
\end{equation}
which is the complement of all $n$ independent ignition attempts failing simultaneously. 
Once ignited, a cell persists in the fire state with probability $p_f \in (0,1)$ and transitions to burnt otherwise.
This ignition model is well-established in fire propagation literature~\cite{drossel1992self, alexandridis2008cellular, zheng2017forest, sullivan2009wildland}.

Beyond the isotropic propagation model, three additional environmental factors are critical in WUI scenarios and are formalized below: wind-driven fire spread, safety-critical infrastructure, and emergent wildfire events.

To capture wind-driven fire spread, we extend~\eqref{eq:fire_spread_iso} with a directional effective neighbor count $n_{\mathrm{eff},i}$~\cite{rothermel1972mathematical, sullivan2009wildland}:
\begin{equation}
n_{\mathrm{eff},i} = \sum_{k \in \mathcal{N}_i^F} \exp\!\left(\kappa\, \cos\theta_k\right),
\label{eq:n_eff}
\end{equation}
where $\mathcal{N}_i^F$ denotes the set of burning neighbors of cell $i$, $\theta_k$ is the angle between the propagation vector from burning neighbor $k$ to target cell $i$ and the wind vector $\mathbf{W}_t$, and $\kappa \geq 0$ controls wind intensity. The wind-adjusted ignition probability is obtained by replacing $n$ with $n_{\mathrm{eff},i}$ in~\eqref{eq:fire_spread_iso}:
\begin{equation}
P(x_{t+1,i}=F \mid x_{t,i}=H) = 1 - (1-\alpha)^{n_{\mathrm{eff},i}}.
\label{eq:fire_spread_wind}
\end{equation}
The kernel $\exp(\kappa \cos\theta)$ amplifies propagation downwind ($\cos\theta \approx 1$) and attenuates it upwind ($\cos\theta \approx -1$), consistent with the Rothermel fire spread model~\cite{rothermel1972mathematical} and its cellular automaton adaptations~\cite{alexandridis2008cellular, zheng2017forest}. When $\kappa = 0$, the model reduces to the isotropic case~\eqref{eq:fire_spread_iso}.
The wind field $\mathbf{W}_t = (v_t, \phi_t)$ is a time-varying vector parameterized by speed $v_t$ and direction $\phi_t$, with effective wind strength $\kappa = \kappa_0 \cdot v_t$ for a base sensitivity $\kappa_0$.

We denote the set of safety-critical infrastructure as $\mathcal{C}_{\mathrm{infra}} = \{c_1, \dots, c_M\}$, encompassing facilities and protected areas such as hospitals, power stations, and residential zones.
Each element $c_j$ occupies a spatial footprint $\mathcal{A}_j \subseteq \mathcal{G}$ with an associated importance weight $\omega_j > 0$ that encodes relative protection priority across zones.

In real WUI environments, secondary ignitions from firebrand spotting, lightning, and infrastructure failures frequently create spatially non-contiguous, multi-front threats~\cite{koo2010firebrands, cardoso2025systematic}.
This work explicitly models these threats as \emph{emergent wildfire events}, i.e., spatio-temporal incidents with unknown ignition time and location, unobservable to the UAV fleet until sensor contact. While emergent wildfires follow the same wind-aware propagation dynamics as the primary fire source (cf.~\eqref{eq:fire_spread_iso}--\eqref{eq:fire_spread_wind}), the fundamental distinction is their \emph{latent} nature: the scheduling system has no prior knowledge of their existence, demanding real-time detection and dynamic resource reallocation enabled by the cognitive layer (Section~\ref{sec:methodology}).

\subsubsection{UAV Model}
The system deploys a bi-level fleet over $\mathcal{G}$, consisting of one CC-UAV $U_{\mathrm{cog}}$ and $N$ tactical execution UAVs $\mathcal{U}_{\mathrm{tac}} = \{u_1, \dots, u_N\}$. All UAVs share the following baseline capabilities:
\begin{itemize}
    \item Mobility: grid-based navigation on $\mathcal{G}$ with 8-connected adjacency, finite planning horizon $L$, and collision-avoidance constraints;
    \item Sensing: downward-facing thermal sensor with base sensing radius $r_s$ (extended to $r_{s,\mathrm{cog}} \geq r_s$ for the CC-UAV to enable wide-area surveillance) and measurement accuracy $\rho$, i.e., the probability of correctly identifying the true cell state: $P(y_{t,i} = x_{t,i}) = \rho$.
\end{itemize}

\paragraph{Tactical UAVs}
Each $u_k \in \mathcal{U}_{\mathrm{tac}}$ carries a finite suppressant capacity $\mathcal{Q}_k$, consumed when extinguishing fire within suppression radius $r_o$.
\rev{Tactical UAVs do not communicate peer to peer. Following the scheduling backbone~\cite{chen2024soscheduler}, their paths and suppression actions are computed centrally by sequential allocation over the shared utility landscape (Section~\ref{subsec:formulate}) under kinematic and capacity constraints, and are then dispatched for onboard execution. Each $u_k$ uploads its sensor observations, position, and remaining suppressant capacity to the CC-UAV once per planning step. As in the backbone architecture, the uplink carries abstracted cell states together with a short status record rather than raw visual data, so that the exchange requires only low bandwidth and the optimization of communication latency lies outside the scope of this work~\cite{chen2024soscheduler}.}

\paragraph{Cognitive Commander UAV}
The CC-UAV $U_{\mathrm{cog}}$ is designed for early detection of emergent wildfire events via its extended sensing range. It carries no suppressant payload and has no authority to issue low-level motion commands to the tactical fleet. 
Its core role is to aggregate observations from both its own sensors and the tactical fleet to maintain a unified global Bayesian belief map, which is broadcast to all tactical UAVs for consistent situational awareness across the fleet. The CC-UAV also interfaces with an LLM for semantic reasoning and issues only bounded priority signals that modulate the tactical swarm's utility landscape via downlink broadcast.
Its cognitive functions are detailed in Section~\ref{sec:methodology}.

\rev{We emphasize that $U_{\mathrm{cog}}$ denotes a \emph{logical coordination role} rather than a specific airborne platform. The scheduling backbone we build upon assigns the same fusion-and-scheduling role to a ground-based edge server~\cite{chen2024soscheduler}; CogScheduler relocates this role onto an aerial platform to exploit an extended field of view for early detection of emergent events, and inherits the star topology of that architecture. Consequently, the role can equally be hosted on a ground station, a command vehicle, or a designated backup UAV. Two failure modes follow from this structure\rdel{ and are treated separately in this work}. If \rdel{the cognitive layer alone}\rrev{only the cognitive layer} becomes unavailable, for instance when the language model cannot be reached, no modulation signal is emitted and the system reverts exactly to \rdel{the behavior of }the underlying scheduler, a property we verify \rdel{empirically }in Section~\ref{subsec:overall}. If the coordination role is lost entirely, global fusion and scheduling are interrupted until the role is re-hosted. We assume throughout that $U_{\mathrm{cog}}$ remains operational\rdel{, and discuss}\rrev{ and leave} distributed coordination and adversarial resilience \rdel{as directions for future work in}\rrev{to} Section~\ref{sec:discussion}.}

\subsubsection{Bayesian Belief Maintenance}
To bridge noisy sensor observations and the scheduling pipeline, the system maintains a shared global Bayesian belief map over $\mathcal{G}$. Given the latent fire state $x_{t,i}$ and the cumulative observations $\{y_{\tau,i}\}_{\tau=1}^{t}$ collected by the UAV fleet, we denote the posterior belief by
\begin{equation}
b_t(x_{t,i}) = P\!\left(x_{t,i} \mid y_{1:t,i}\right),
\label{eq:belief}
\end{equation}
satisfying $\sum_{c \in \{H,F,B\}} b_t(x_{t,i}=c) = 1$ for all $i \in \mathcal{G}$. 
This posterior is maintained via a standard predict-update Bayesian filter (detailed in Section~\ref{sssec:obs_fusion}), incorporating the stochastic fire propagation model and incoming sensor measurements.
From the belief map, we derive the fire confidence $p_{t,i} = b_t(x_{t,i}{=}F)$, i.e., the posterior probability that cell~$i$ is actively on fire.

\subsection{Problem Formulation}
\label{subsec:formulate}
Following SOScheduler~\cite{chen2024soscheduler}, the multi-UAV
scheduling problem is formulated as maximizing a cumulative suppression
criterion over the mission horizon $T$:
\begin{equation}
\max_{\mu_{1:N}^{1:T},\, a_{1:N}^{1:T}} \;
U^T\!\left(x_{1:D^2}^T\right),
\label{eq:sos_objective}
\end{equation}
where $U^T(\cdot)$ is the cumulative suppression objective defined
in~\cite{chen2024soscheduler} evaluated over the joint state of all
$D^2$ cells at terminal step $T$, subject to the environment
dynamics~\eqref{eq:fire_spread_iso}--\eqref{eq:fire_spread_wind},
UAV kinematics, and suppressant capacity constraints. Here $\mu_k^t$
and $a_k^t$ denote the motion and suppression actions of UAV $u_k$ at
step $t$, respectively. We briefly review the SOScheduler scheduling
mechanism that serves as the base utility computation and path planning
backbone.

\paragraph{Information gain.}
The sensing utility $S_i(t) = H_i(t)$ captures the epistemic value of
observing cell~$i$, where
\begin{equation}
H_i(t) = -\!\sum_{c \in \{H,F,B\}} b_t(x_{t,i}{=}c)\log b_t(x_{t,i}{=}c)
\label{eq:entropy}
\end{equation}
is the belief entropy of cell~$i$, where high-entropy cells are uncertain
and benefit most from observation.

\paragraph{Suppression gain.}
The operational utility identifies active fire-front cells amenable to
suppression:
\begin{equation}
O_i(t) = \mathbb{I}\!\left[
  \hat{x}_{t,i} = F \;\wedge\;
  \exists\, j \in \mathcal{N}_i^4 : \hat{x}_{t,j} = H \;\wedge\;
  p_{t,i} > 0.5
\right],
\label{eq:suppression_gain}
\end{equation}
where $\hat{x}_{t,i} = \arg\max_c b_t(x_{t,i}{=}c)$ is the MAP state
estimate and $\mathcal{N}_i^4$ denotes the 4-connected neighbors of
cell~$i$.

The two objectives are fused through a spatiotemporal confidence map
$\lambda_i(t) \in [0,1]$ that reflects the cumulative observation
density and current uncertainty at each cell:
\begin{equation}
\lambda_i(t) = 1 - \exp\!\left(-\frac{\Omega_i(t)}{H_i(t) +
\epsilon}\right),
\label{eq:confidence}
\end{equation}
where $\Omega_i(t)$ accumulates Gaussian-weighted observation counts
from nearby UAVs (see~\cite{chen2024soscheduler} for details) and $\epsilon > 0$ prevents division by zero.
The base scheduling utility is:
\begin{equation}
u_i^{\mathrm{SOS}}(t) = \lambda_i(t) \cdot \bar{O}_i(t) +
\bigl(1 - \lambda_i(t)\bigr) \cdot \bar{S}_i(t),
\label{eq:sos_utility}
\end{equation}
where $\bar{O}_i$ and $\bar{S}_i$ are the suppression and information
gains convolved with the UAV's operational and sensing footprints,
respectively, and then normalized. High-confidence regions prioritize
suppression; low-confidence regions prioritize exploration.

Each UAV then plans a finite-horizon path by constructing a directed acyclic
graph (DAG) over reachable cells within its planning horizon and
computing the longest weighted path using the utility scores as edge
weights~\cite{chen2024soscheduler}. A temporal discount factor
$\delta \in (0,1)$ is applied to previously planned cells to promote
spatial diversity across the fleet.

However, $u_i^{\mathrm{SOS}}$ is agnostic to infrastructure criticality and cannot reason about emergent semantic events, i.e., the cognitive rigidity identified in Section~\ref{sec:intro}. 
To address this limitation, we formulate the following cognitive modulation problem.

Our goal is to design a \emph{cognitive modulation policy} $\pi_{\mathrm{cog}}$ that transforms the base utility into a modulated utility:
\begin{equation}
u'_i(t) = \mathcal{M}\!\left(u_i^{\mathrm{SOS}}(t),\; \pi_{\mathrm{cog}}(t)\right),
\label{eq:modulation}
\end{equation}
subject to three core design requirements derived from WUI wildfire response specifications and LLM-in-the-loop safety constraints:
\begin{enumerate}
    \item[R1.] Zero overhead: absent WUI threats (no infrastructure zones,
    no emergent wildfires, no wind), $u'_i(t) = u_i^{\mathrm{SOS}}(t)$ for all
    $i, t$, so the cognitive layer is transparent and backward compatible with
    the validated backbone.

    \item[R2.] Infrastructure-aware prioritization: when active fire threatens
    the footprints $\bigcup_j \mathcal{A}_j$, the modulated utility satisfies
    $u'_i(t) \geq u_i^{\mathrm{SOS}}(t)$ within the threatened zone, biasing
    allocation toward safety-critical facilities in the manner of incident-command
    triage.

    \item[R3.] Bounded amplification: The modulation ratio
    is uniformly bounded:
    \begin{equation}
    \sup_{i,t} \frac{u'_i(t)}{u_i^{\mathrm{SOS}}(t)} \leq C_{\max},
    \label{eq:bounded_ratio}
    \end{equation}
    where $C_{\max}$ is a known constant determined a priori by design parameters (Proposition~\ref{prop:bounded}). This bound acts as the core safety guardrail for the LLM-in-the-loop architecture, preventing unbounded semantic outputs from monopolizing UAV resources or destabilizing the scheduling system.
\end{enumerate}

\section{Methodology}
\label{sec:methodology}

\subsection{System Overview}
\label{sec:overview}

\begin{figure*}[!htbp]
  \centering
  \includegraphics[width=0.95\textwidth]{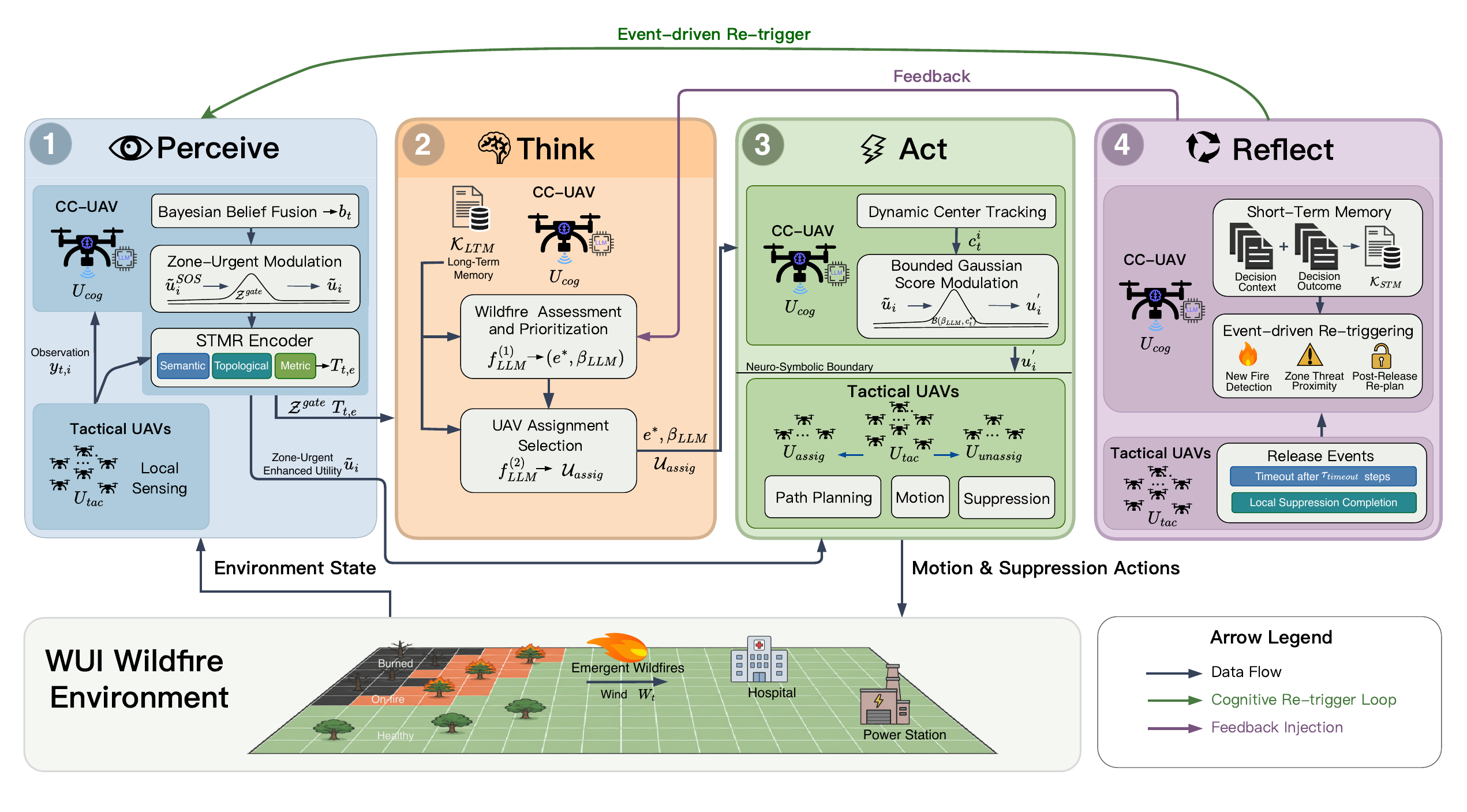}
  \caption{Overview of the CogScheduler framework. The CC-UAV executes a Perceive--Think--Act--Reflect cognitive cycle that modulates the scheduling backbone's utility landscape through bounded semantic biasing. The tactical execution swarm continuously runs the graph-based scheduler, receiving priority signals from the cognitive layer.}
  \label{fig:overview}
\end{figure*}

CogScheduler organizes the UAV fleet into a dual-tier cognitive architecture, where a CC-UAV at the edge layer steers a tactical execution swarm through bounded semantic guidance.
The two tiers are coupled through a neuro-symbolic mechanism orchestrated by a closed-loop P-T-A-R cognitive cycle, as illustrated in Fig.~\ref{fig:overview}.

Building on the bi-level fleet defined in Section~\ref{subsec:model}, we assign distinct cognitive roles to each tier.
The CC-UAV $U_{\mathrm{cog}}$ interfaces with an LLM reasoning module that maintains global semantic situational awareness.
It aggregates perceptual data, encodes emergent incidents into an STMR (Section~\ref{sssec:stmr}), performs context-aware fire prioritization, and issues bounded semantic bias signals to modulate the scheduling utility landscape (Section~\ref{subsec:act}) without directly generating low-level control commands.
On the execution side, the tactical swarm $\mathcal{U}_{\mathrm{tac}}$ receives these priority signals through the bounded modulation mechanism and executes maneuvers via graph-based path-planning algorithms.
This separation ensures that the LLM's stochastic outputs are always bounded by design (Proposition~\ref{prop:bounded}), combining the flexibility of neural reasoning with the predictability of symbolic execution.

\rev{The framework spans three computational tiers\rdel{, which we distinguish explicitly to avoid ambiguity}. At the \emph{platform tier}, tactical UAVs perform local sensing and execute dispatched paths with onboard controllers. At the \emph{edge tier}, the CC-UAV hosts all numerical computation of the framework, namely belief fusion, zone-urgency scoring, STMR encoding, bounded modulation, and the scheduler itself. All of these are lightweight and run without hardware acceleration. At the \emph{cloud tier}, the language model is invoked remotely through an OpenAI-compatible API gateway. No language-model weights are stored or executed on the CC-UAV or on any tactical platform, so the framework imposes no on-board requirement for language-model inference. The \rdel{interface between the edge and cloud tiers}\rrev{edge--cloud interface} carries only a compact structured payload\rdel{, and the round-trip cost it incurs is measured and reported in}\rrev{, whose round-trip cost is reported in} Section~\ref{sssec:overhead}.}

Sections~\ref{subsec:perceive}--\ref{subsec:reflect} present the four modules that instantiate this cycle, and Algorithm~\ref{alg:cogscheduler} formalizes the complete pipeline.

\begin{algorithm}[t]
  \caption{CogScheduler Planning Loop}
  \label{alg:cogscheduler}
  \begin{algorithmic}[1]
  \Require Grid $\mathcal{G}$, UAV fleet $\mathcal{U}$, safety zones $\mathcal{C}_{\mathrm{infra}}$, wind $\mathbf{W}_t$
  \State Build zone-urgency map $\mathcal{Z}(\cdot)$ via~\eqref{eq:zone_urgency}
  \State Initialize belief $b_0$, confidence $\lambda_0$, STM $\mathcal{K}_{\mathrm{STM}} \leftarrow \emptyset$
  \State $\mathcal{U}_{\mathrm{assign}} \leftarrow \emptyset$, $B_i \leftarrow 0 \;\forall i$ \Comment{No active cognitive bias}
  \For{each planning step $t = 0, 1, \dots, T$}
      \State Update belief $b_t$ via Bayesian filtering
      \State Compute $\bar{S}_i$, $\bar{O}_i$, confidence $\lambda_i(t)$ via~\eqref{eq:confidence}
      \State Compute base utility $u_i^{\mathrm{SOS}}$ via~\eqref{eq:sos_utility}
      \State $\tilde{u}_i \leftarrow \lambda_i \bar{O}_i \mathcal{Z}^{\mathrm{gate}}(i) + (1{-}\lambda_i)\bar{S}_i$ \Comment{\textbf{Perceive}}
      \If{\textsc{CognitiveTrigger}$(t, \bar{O}, \mathcal{C}_{\mathrm{infra}})$} \Comment{\textbf{Reflect}}
        \State Encode incidents via STMR: $\{T_{t,e}\}$ \Comment{\textbf{Perceive}}
        \State $(e_t^\star, \beta_t^{\mathrm{LLM}}) \leftarrow f_{\mathrm{LLM}}^{(1)}(\cdot)$ \Comment{\textbf{Think}}
        \State $\mathcal{U}_{\mathrm{assign}} \leftarrow f_{\mathrm{LLM}}^{(2)}(e_t^\star, \mathcal{U}_{\mathrm{status}})$ \Comment{\textbf{Think}}
        \State Construct Gaussian bias $B_i$ via~\eqref{eq:beta_blob} \Comment{\textbf{Act}}
        \State Record decision in $\mathcal{K}_{\mathrm{STM}}$ \Comment{\textbf{Reflect}}
      \EndIf
      \For{each UAV $u_k \in \mathcal{U}$}
          \If{$u_k \in \mathcal{U}_{\mathrm{assign}}$}
              \State $u'_i \leftarrow \tilde{u}_i \cdot (1 + B_i)$
          \Else
              \State $u'_i \leftarrow \tilde{u}_i$
          \EndIf
          \State $\mathrm{path}_k \leftarrow \textsc{DAG-LongestPath}(u'_i)$
      \EndFor
      \State Execute paths; update $\lambda(t)$ \Comment{\textbf{Act}}
      \State Release expired UAVs from $\mathcal{U}_{\mathrm{assign}}$ \Comment{\textbf{Act}}
      \State Update STM $\mathcal{K}_{\mathrm{STM}}$ \Comment{\textbf{Reflect}}
  \EndFor
  \end{algorithmic}
  \end{algorithm}

\subsection{Perception and STMR Encoding}
\label{subsec:perceive}

The \emph{Perceive} step accomplishes three complementary tasks: 
(i)~collaborative observation fusion and fire-state estimation, which aggregates sensor data from the entire fleet into a unified Bayesian belief map; 
(ii)~infrastructure-aware zone-urgency modulation, which amplifies the scheduling utility near safety-critical facilities when fire threatens them; 
and (iii)~STMR encoding, which bridges the numerical belief map and the LLM's linguistic reasoning space. 
Throughout this module, each tactical UAV $u_k \in \mathcal{U}_{\mathrm{tac}}$ is responsible only for local sensing, collecting observations within its field of view and uploading them to the CC-UAV. 
All fusion, urgency modulation, and semantic encoding are performed centrally on the CC-UAV $U_{\mathrm{cog}}$.

\subsubsection{Collaborative observation fusion and fire-state estimation}
\label{sssec:obs_fusion}

At each planning step $t$, every UAV in the fleet collects noisy
observations of the cells within its field of view.  The measurement
model of cell~$i$ observed by UAV~$r$ is:
\begin{equation}
p^{[r]}(y_{t,i} \mid x_{t,i}) =
\begin{cases}
  \rho, & y_{t,i} = x_{t,i},\\[2pt]
  \dfrac{1-\rho}{|\mathcal{X}|-1}, & y_{t,i} \neq x_{t,i},
\end{cases}
\label{eq:measure_model}
\end{equation}
where $\rho \in (0,1)$ is the measurement accuracy and
$\mathcal{X}=\{H,F,B\}$ is the discrete state space.
Each observation is assumed to depend only on the state of the
corresponding cell, and measurement noise is independent across UAVs.

The CC-UAV has an extended sensing radius
$r_{s,\mathrm{cog}} \geq r_s$, the effective observation set for
cell~$i$ at time~$t$ is:
\begin{equation}
\mathcal{Y}_{t,i}
  = \bigl\{y_{t,i}^{(r)} : r \in \mathcal{U},\;
      i \in \mathcal{V}_r^t\bigr\},
\label{eq:obs_set}
\end{equation}
where $\mathcal{U} = \{U_{\mathrm{cog}}\} \cup \mathcal{U}_{\mathrm{tac}}$
is the full fleet, and $\mathcal{V}_r^t$ denotes the field of view of
UAV~$r$ at time~$t$, determined by sensing radius $r_{s,\mathrm{cog}}$ for the CC-UAV and $r_s$ for tactical UAVs.
Assuming conditional independence across UAVs, the joint likelihood
for cell~$i$ is:
\begin{equation}
p(\mathcal{Y}_{t,i} \mid x_{t,i})
  = \prod_{y\,\in\,\mathcal{Y}_{t,i}} p^{[r(y)]}(y \mid x_{t,i}).
\label{eq:joint_likelihood}
\end{equation}

The CC-UAV maintains a global Bayesian belief map
$\{b_t(\cdot)\}_{i\in\mathcal{G}}$ (cf.~\eqref{eq:belief}) by
performing a predict--correct recursion at each step.  Let
$K_{t,i}$ denote the number of neighbors of cell~$i$ that are on fire,
and let $a_{t,i}$ represent the suppression control applied to cell~$i$.
The belief update is:
\begin{equation}
  \begin{split}
  b_t(x_{t,i}) &\propto p(\mathcal{Y}_{t,i} \mid x_{t,i})
    \sum_{x_{t-1,i}} b_{t-1}(x_{t-1,i}) \\
    &\quad \times \sum_{K=0}^{|\mathcal{N}_i|}
      p(x_{t,i}\mid x_{t-1,i},K,a_{t,i})\,
      P(K \mid \boldsymbol{b}_{t-1}),
  \end{split}
  \label{eq:belief_update}
\end{equation}
where $P(K\mid\boldsymbol{b}_{t-1})$ is derived from the fire-state
beliefs of cell~$i$'s neighbors, and
$p(x_{t,i}\mid x_{t-1,i},K,a_{t,i})$ is the state transition kernel
incorporating the wind-aware ignition model~\eqref{eq:fire_spread_wind} and the fire persistence probability $p_f$.
The updated belief map is broadcast to all tactical UAVs, ensuring
consistent situational awareness across the fleet.

Compared with the observation fusion in
SOScheduler~\cite{chen2024soscheduler}, CogScheduler introduces two
structural changes: (i)~the CC-UAV's extended field of view
contributes observations over a substantially larger area, improving
early detection of emergent fires; 
and (ii)~the belief map serves as the shared substrate for both the symbolic scheduling pipeline and the downstream STMR encoder (Section~\ref{sssec:stmr}), which decouples numerical state estimation from cognitive reasoning.

\subsubsection{Infrastructure-aware zone-urgency modulation}
\label{sssec:zone_urgency}

When fire activity is detected near safety-critical infrastructure, the
scheduling utility must be amplified to prioritize protective
response.  To this end, the CC-UAV constructs a zone-urgency
modulation map $\mathcal{Z}(\cdot)$ over the grid.  For each
infrastructure $c_j \in \mathcal{C}_{\mathrm{infra}}$, a Gaussian bump
is placed on its footprint~$\mathcal{A}_j$:
\begin{equation}
\mathcal{Z}(i) = 1 + \sum_{c_j \in \mathcal{C}_{\mathrm{infra}}}
  w_{\mathrm{base}} \cdot \omega_j \cdot
  \frac{G_\sigma\!\left(i;\,\mathcal{A}_j\right)}{\max G_\sigma},
\label{eq:zone_urgency}
\end{equation}
where $G_\sigma$ is a Gaussian kernel with bandwidth~$\sigma$, $w_{\mathrm{base}} > 0$ is a global amplification factor that controls the overall strength of the zone-urgency boost across all infrastructure (higher values yield stronger prioritization of safety-critical regions), and $\omega_j$ is the per-infrastructure importance weight that encodes relative protection priority.
The map satisfies $\mathcal{Z}(i)\geq 1$ everywhere, ensuring that regions far from all
infrastructure retain their original utility.

The zone-urgency map modulates the suppression component of the
dual-criterion utility:
\begin{equation}
\tilde{u}_i = \lambda_i \cdot \bar{O}_i \cdot \mathcal{Z}(i)
  + (1-\lambda_i)\cdot \bar{S}_i,
\label{eq:utility_zone}
\end{equation}
where $\lambda_i$ is the confidence map from~\eqref{eq:confidence}.
To prevent UAVs from being attracted to fire-free zones, we
introduce a fire-gated activation: let
$\mathcal{F}_i = \max_{j\in\mathcal{N}_i} O_j$ be the
maximum suppression gain in the local neighborhood of cell~$i$.
The urgency boost is applied only where active fire is present:
\begin{equation}
\mathcal{Z}^{\mathrm{gate}}(i)
  = 1 + \bigl(\mathcal{Z}(i)-1\bigr)\cdot\mathbb{I}(\mathcal{F}_i>0).
\label{eq:fire_gate}
\end{equation}
This fire-gated design ensures that zone-urgency acts as a
conditional amplifier. It intensifies resource allocation only
when fire genuinely threatens infrastructure, rather than
unconditionally biasing the fleet toward protected areas.
In all subsequent equations, $\mathcal{Z}^{\mathrm{gate}}(i)$
replaces $\mathcal{Z}(i)$ in~\eqref{eq:utility_zone}; we drop the
superscript where unambiguous.

\subsubsection{Semantic-Topo-Metric Representation (STMR)}
\label{sssec:stmr}

Given the fused belief map and the zone-urgency modulation from the preceding stages, the remaining task of the \emph{Perceive} phase is to encode emergent fire incidents into a representation amenable to LLM reasoning. A critical challenge in WUI wildfire response lies in the modality mismatch between numerical grid states and the LLM's linguistic reasoning space. To bridge this gap, we propose the STMR encoder $\Phi_{\mathrm{STMR}}$ that maps emergent incidents into compact, verifiable, and ablation-ready structured descriptions.

The STMR encoder takes as inputs the attributes of emergent wildfire event $e$ at time $t$ (including its spatial location $\ell_{t,e}$ and estimated extent), the wind field $\mathbf{W}_t$, and the safety-critical infrastructure context $\mathcal{C}_{\mathrm{infra}}$. It processes these inputs to extract pairwise relations among them, organizing the output into a structured semantic tuple comprising three dimensions:
\begin{equation}
\begin{aligned}
T_{t,e} &= \Phi_{\mathrm{STMR}}\!\left(
  \ell_{t,e}, \mathbf{W}_t, \mathcal{C}_{\mathrm{infra}};\,\mathcal{S}
  \right) \\
&= \langle R^{\mathrm{sem}}_{t,e},\;
          R^{\mathrm{topo}}_{t,e},\;
          R^{\mathrm{metric}}_{t,e} \rangle,
\end{aligned}
\label{eq:stmr_tuple}
\end{equation}
where $\mathcal{S}$ denotes a fixed JSON schema.

The semantic dimension $R^{\mathrm{sem}}_{t,e}$ captures the incident identity and domain context, including the fire ID, threatened zone names, and wind-related flags, grounding the LLM's reasoning in domain-relevant semantics.

The topological dimension $R^{\mathrm{topo}}_{t,e}$ encodes directional relationships among the fire, the wind, and safety zones, including the cosine of the relative angle, a boolean downwind indicator, and a synthesized threat descriptor such as ``downwind-close''. These structured relations provide the LLM with qualitative spatial context while abstracting away raw grid coordinates.

The metric dimension $R^{\mathrm{metric}}_{t,e}$ supplies precise numerical quantities: wind speed, zone importance weights, and the Chebyshev distance from each fire to the nearest infrastructure boundary:
\begin{equation}
d^{\infty}_{t,e}(c_j) = \min_{\ell \in \mathcal{A}_j}
  \|\ell_{t,e} - \ell\|_{\infty},
\label{eq:cheb_dist}
\end{equation}
where $d^{\infty}_{t,e}(c_j)=0$ indicates encroachment upon the footprint of~$c_j$. Chebyshev distance aligns with the 8-connected grid movement model.

By design, the STMR encoder focuses exclusively on updating dynamic incident relations and is decoupled from \emph{long-term memory} (LTM, see Section~\ref{subsec:think}) associated with scene-processing knowledge.
This decoupling keeps the per-call prompt compact while maintaining a clear separation of concerns between dynamic incident encoding and persistent domain knowledge.

\subsection{LLM-Based Cognitive Reasoning}
\label{subsec:think}

In the \emph{Think} step, given the STMR-encoded incident descriptions from the perception module, the CC-UAV's LLM performs two sequential reasoning tasks via separate inference calls, namely fire prioritization and resource allocation.

Before detailing the reasoning protocol, we introduce the LTM module that conditions every LLM invocation.
The LTM is a structured knowledge base injected into the system prompt at session initialization, authored from established incident-command doctrine and wildfire response practices. 
It encapsulates the CC-UAV's role definition, prioritization heuristics such as ranking safety-zone boundary threats above fire patch size, qualitative domain physics rules governing wind-fire interactions, and reflection principles for interpreting historical outcomes. This provides the LLM with task-grounded domain knowledge without requiring in-context learning or fine-tuning.

\subsubsection{Wildfire assessment and prioritization}
Let $\mathcal{I}_t$ denote the set of active emergent wildfire incidents at decision cycle $t$. 
The LLM receives a structured JSON payload containing the STMR descriptions $\{T_{t,e}\}_{e \in \mathcal{I}_t}$, the UAV fleet status $\mathcal{U}_{\mathrm{status}}$, the LTM $\mathcal{K}_{\mathrm{LTM}}$, and STM $\mathcal{K}_{\mathrm{STM}}$ feedback if the \emph{Reflect} stage is active. The model processes this payload and outputs a constrained decision:
\begin{equation}
\begin{aligned}
(e_t^\star, \beta_t^{\mathrm{LLM}}) &= f_{\mathrm{LLM}}^{(1)}\!\left(\{T_{t,e}\}_{e \in \mathcal{I}_t}, \mathcal{U}_{\mathrm{status}}, \mathcal{K}_{\mathrm{LTM}}, \mathcal{K}_{\mathrm{STM}}\right),\\
\beta_t^{\mathrm{LLM}} &\in [0,\, \beta_{\max}],
\end{aligned}
\label{eq:llm_bias}
\end{equation}
where $e_t^\star$ is the selected priority incident and $\beta_t^{\mathrm{LLM}} \in [0,\, \beta_{\max}]$ is a semantic urgency coefficient bounded by a pre-specified parameter $\beta_{\max} > 0$. This explicit bound, enforced alongside a strict JSON output schema, ensures that the LLM's influence remains auditable.

\subsubsection{UAV assignment selection}
Given the selected emergent wildfire incident $e_t^\star$ and the current fleet state, the LLM selects a subset of UAVs for targeted assignment:
\begin{equation}
\mathcal{U}_{\mathrm{assign}} = f_{\mathrm{LLM}}^{(2)}\!\left(e_t^\star, \mathcal{U}_{\mathrm{status}}, \mathcal{F}_{\mathrm{stats}}\right), \quad |\mathcal{U}_{\mathrm{assign}}| \leq k,
\label{eq:llm_assign}
\end{equation}
where $\mathcal{F}_{\mathrm{stats}}$ summarizes the fleet state (positions, remaining suppressant, and current assignments), and $k$ is the maximum number of UAVs that may be simultaneously assigned, set as $k = \lfloor r \cdot N \rfloor$ with assignment ratio $r$ from Table~\ref{tab:sim_params}.

To ensure system reliability, CogScheduler implements \emph{graceful degradation}. If either LLM call fails, the system automatically falls back to the zone-urgency-enhanced utility $\tilde{u}_i$ without cognitive modulation, thereby preserving the non-cognitive scheduling variant.
\rev{The choice of reasoning backbone enters this module only through the structured interface, not through free-form planning. We evaluate 14 backbones spanning six families in Section~\ref{sssec:llm_backbone}: the high-performing backbones collapse onto two tight operating points spanning three families, and a sub-15B model attains near-parity with GPT-4\rdel{, so scheduling quality is not predicted by parameter count}. We attribute this compression to the STMR interface: because both the input payload and the output schema in~\eqref{eq:llm_bias} and~\eqref{eq:llm_assign} are typed and bounded, the module requires the backbone to populate a fixed structure rather than to plan autonomously. Malformed or missing responses are absorbed by the graceful-degradation path above. A weaker backbone therefore reduces the cognitive layer's benefit, and it can still degrade mission outcomes by selecting the wrong incident, but its influence on the scheduler remains confined to the bounded modulation of~\eqref{eq:priority_reweight}, so the kinematic and capacity constraints enforced by the planner continue to hold. We claim bounded cognitive influence and preservation of physical feasibility, not correctness of the resulting task decision.}

\subsection{Bounded Semantic Modulation and UAV Dispatch}
\label{subsec:act}

The \emph{Act} step translates the reasoning outputs into physical scheduling actions through two complementary mechanisms, namely score modulation and targeted UAV dispatch.

\subsubsection{Gaussian score modulation}

Given the LLM output $(e_t^\star, \beta_t^{\mathrm{LLM}})$, we construct a spatially localized Gaussian bias field centered on the priority incident:
\begin{equation}
B_i = (1 + \beta_t^{\mathrm{LLM}}) \cdot \gamma \cdot \frac{G_{\sigma_b}\!\left(i;\, c_t^\star\right)}{\max G_{\sigma_b}},
\label{eq:beta_blob}
\end{equation}
where $c_t^\star$ is the spatial center of incident $e_t^\star$, $\sigma_b$ controls the spatial extent of influence, and $\gamma$ is a fixed gain factor that bounds the overall strength of cognitive modulation independently of the LLM's per-call output $\beta_t^{\mathrm{LLM}}$. The modulated utility is computed via multiplicative blending:
\begin{equation}
u'_i = \tilde{u}_i \cdot (1 + B_i),
\label{eq:priority_reweight}
\end{equation}
where $\tilde{u}_i$ is the zone-urgency-enhanced utility from~\eqref{eq:utility_zone}. 
This creates a spatially localized bias peak on the scheduling landscape that attracts assigned UAVs toward the priority fire without overriding the underlying utility structure.

\paragraph{Dynamic center tracking}
The modulation center $c_t^\star$ is dynamically updated at each planning step to track the active fire cell closest to any safety zone boundary, weighted by zone importance, rather than remaining fixed at the static incident center. This ensures that the semantic bias adapts to fire spread dynamics in real time.

\begin{proposition}[Bounded Amplification]
  \label{prop:bounded}
  Under the CogScheduler modulation~\eqref{eq:utility_zone}--\eqref{eq:priority_reweight}, the maximum utility amplification ratio satisfies:
  \begin{multline}
  \sup_{i,t} \frac{u'_i(t)}{u_i^{\mathrm{SOS}}(t)} \leq \underbrace{\bigl(1 + w_{\mathrm{base}} \cdot \omega_{\max}\bigr)}_{\text{zone-urgency}} \\
  \cdot\; \underbrace{\bigl(1 + (1 + \beta_{\max}) \cdot \gamma\bigr)}_{\text{Gaussian bias}} \triangleq C_{\max},
  \label{eq:cmax}
  \end{multline}
  where $\omega_{\max} = \max_j \omega_j$.
\end{proposition}

\begin{proof}
From~\eqref{eq:zone_urgency}, $\mathcal{Z}(i) \leq 1 + w_{\mathrm{base}} \cdot \omega_{\max}$ since the normalized Gaussian satisfies $G_\sigma / \max G_\sigma \leq 1$. Since $\tilde{u}_i \leq u_i^{\mathrm{SOS}} \cdot \mathcal{Z}(i)$ (the zone-urgency map only multiplies the suppression component, which is at most $u_i^{\mathrm{SOS}}$), and from~\eqref{eq:beta_blob}, $B_i \leq (1 + \beta_{\max}) \cdot \gamma$, we obtain $u'_i = \tilde{u}_i \cdot (1 + B_i) \leq u_i^{\mathrm{SOS}} \cdot (1 + w_{\mathrm{base}} \cdot \omega_{\max}) \cdot (1 + (1 + \beta_{\max}) \cdot \gamma)$.
\end{proof}

The explicit factored form of $C_{\max}$ makes each design parameter's contribution to the amplification bound individually transparent and tunable. Concrete parameter values and the resulting numerical bound are reported in Section~\ref{subsec:setup}. This fulfills requirement R3 from Section~\ref{subsec:formulate}\rdel{ and ensures that the LLM cannot monopolize the entire UAV fleet toward a single target}.
\rev{Beyond its numerical value, the bound rests on a structural property \rdel{that }\rrev{of }the multiplicative form in~\eqref{eq:priority_reweight}\rdel{ supplies and that an additive alternative does not}. Because the semantic bias enters as a factor on $\tilde{u}_i$, the ratio in~\eqref{eq:cmax} is invariant to the scale of the base utility\rdel{:}\rrev{, so} $C_{\max}$ is determined by the design parameters alone and is \rdel{therefore }known before deployment. Under additive blending $u'_i = \tilde{u}_i + B_i$\rdel{ the same nominal gain yields an amplification}\rrev{, the} ratio \rdel{that }depends on the run-time distribution of $\tilde{u}_i$, which varies with belief entropy, observation confidence, and fire geometry, and \rdel{consequently}\rrev{therefore} admits no a-priori bound. Section~\ref{sssec:bound_invert} isolates this difference empirically\rdel{ by holding the language model's output fixed and varying only the operator}.}

\subsubsection{Dispatch execution and timeout release}

The UAV subset selected by the cognitive reasoning module, $\mathcal{U}_{\mathrm{assign}}$ in~\eqref{eq:llm_assign}, plans paths using the cognitively modulated utility $u'_i$ as edge weights in the DAG-based planner, which biases their trajectories toward the priority incident. The remaining UAVs continue to optimize the zone-urgency-enhanced utility $\tilde{u}_i$, thereby maintaining global monitoring and suppression coverage. To prevent indefinite resource lock-in, an assigned UAV is released upon task completion or after $\tau_{\mathrm{timeout}}$ planning steps, whichever occurs first, after which it reverts to the base utility $\tilde{u}_i$.

The LLM's influence is restricted to bounded score modulation and targeted UAV assignment. The graph-based optimizer determines all feasible motion and suppression actions under kinematic and capacity constraints, ensuring that untrusted semantic outputs cannot induce physically unsafe behavior.

\subsection{Closed-Loop Re-Assessment and Feedback}
\label{subsec:reflect}

The \emph{Reflect} step closes the loop by enabling history-conditioned re-assessment under evolving threats, through event-driven re-triggering and short-term-memory-based feedback.

\subsubsection{Event-driven re-triggering}
\label{sssec:smart_trigger}

Rather than invoking the LLM at fixed intervals, we adopt an event-driven trigger that activates cognitive re-assessment when the decision context materially changes. The trigger fires when any of the following conditions is met:
(i)~New fire detection: previously unprocessed fire candidates are detected from fleet observations;
(ii)~Zone threat proximity: the minimum Chebyshev distance from any active fire front to a safety zone boundary falls below a threshold $d_{\mathrm{threat}}$; or
(iii)~Post-release re-planning: a previous UAV assignment has been released (via timeout or local suppression completion), making resources available for reallocation.
Protective guards, including a minimum activation step $t_{\mathrm{min}}$, a cooldown interval $\Delta_{\mathrm{cool}}$, and a maximum invocation count $n_{\max}$, limit call frequency while retaining responsiveness to safety-critical events.
\rev{The threshold $d_{\mathrm{threat}}$ is calibrated so that the lead time granted by the trigger covers the worst-case dispatch window. Under 4-neighbor ignition the fire front advances at most one cell per propagation event, i.e., at a speed of $1/\Delta t$ cells per step, whereas a UAV moves up to one cell per step, so the binding constraint is the dispatch window rather than transit. A dispatched UAV is released after at most $\tau_{\mathrm{timeout}}$ steps, during which the front advances $\tau_{\mathrm{timeout}}/\Delta t$ cells. The UAV must additionally engage the front at least $r_o$ cells outside the zone boundary, and one further cell accounts for the strict inequality in the trigger test, which fires only when the front is closer than $d_{\mathrm{threat}}$. This yields $d_{\mathrm{threat}} = \tau_{\mathrm{timeout}}/\Delta t + r_o + 1 = 30/5 + 1 + 1 = 8$ cells, equivalently $1.6$\,km at $200$\,m per cell. The latest possible activation is therefore at $d = 7$ cells, whose lead time of $7\Delta t = 35$ steps matches exactly the $30$ steps of the dispatch window plus the $5$ steps the front needs to cross the final $r_o$ cell, so the threshold is tight by construction rather than conservative. It is calibrated at the nominal spread rate and not re-tuned per condition\rdel{: under fast spread ($\Delta t = 3$) the same activation distance yields only $21$ steps against the $33$ required, and the guarantee no longer holds, which is consistent with the coverage-versus-containment trade-off observed at fast spread in}\rrev{; the consequence under fast spread is discussed in} Section~\ref{subsec:overall}.}
\rev{The number of cognitive cycles is bounded by construction rather than by a convergence criterion. The invocation budget $n_{\max}$ is a deliberate design parameter that keeps the cognitive overhead predictable, and the guards $t_{\mathrm{min}}$ and $\Delta_{\mathrm{cool}}$ further limit how closely two cycles may be spaced. Within this budget, the full configuration of Section~\ref{sssec:ablation_agent} issues three cycles over a 100-step episode. Re-triggering is what allows the cognitive layer to engage an incident that emerges after the first cycle has already been consumed, and restricting the loop to a single cycle (w/o~Reflect) degrades CFER by $25.7\%$ (Table~\ref{tab:agent_ablation}). Once engaged, the decision is stable: the cycle that follows the injection of the larger decoy incident re-selects the same priority incident with the same urgency coefficient $\beta^{\mathrm{LLM}}=0.90$, despite being presented with a strictly larger candidate set. Since the loop is event-driven rather than iterative, its behavior is characterized by this bounded cycle count and by decision stability, not by convergence to a fixed point\rdel{. Fig.~\ref{fig:cycle_rate} illustrates this for one episode, showing the trigger steps together with the resulting safety-zone damage rate}\rrev{ (see Fig.~\ref{fig:cycle_rate})}.}

\subsubsection{Short-Term Memory (STM) and real-time feedback}
\label{sssec:stm_feedback}

Each cognitive decision is recorded in a STM buffer $\mathcal{K}_{\mathrm{STM}}$, storing the decision context (selected priority, urgency coefficient $\beta_t^{\mathrm{LLM}}$, assigned UAV subset), a zone-level fire-state snapshot at trigger time, and the outcome back-filled upon release (release reason, elapsed steps, and updated zone-state snapshot). Because each LLM invocation produces at most one record, the buffer size is bounded by $n_{\max}$, ensuring controlled context window utilization without requiring explicit eviction policies.
The STM is deliberately kept as a simple append-only buffer rather than a learned memory module, as a fixed-structure memory ensures full auditability of the cognitive agent's decision history, which is critical for safety-critical applications.

\rev{It is worth distinguishing this mechanism from retrieval-augmented generation (RAG), which superficially plays a similar role of supplying additional context to a language model. RAG addresses a knowledge gap by retrieving passages from an external corpus according to semantic similarity with the query, and therefore requires an embedding model, a vector index, and a retriever. The STM addresses a different problem, namely temporal continuity of the agent's own decisions. It stores only decision--outcome pairs generated by the system within the current episode, contains no external knowledge, and is injected in full rather than retrieved selectively, which is feasible precisely because its length is bounded by $n_{\max}$. The absence of a similarity-based retrieval step is a deliberate design choice: every item entering the cognitive payload is deterministically traceable to a prior decision of the system, which preserves the auditability required in safety-critical operation. For the same reason, the LTM introduced in Section~\ref{subsec:think} is a fixed domain-knowledge prompt rather than a retrieval corpus.}

At each subsequent LLM invocation, the accumulated STM history is injected into the cognitive payload alongside a real-time zone-status summary reporting the instantaneous per-zone on-fire ratios and cumulative damage. While the STM provides historical snapshots from prior decision points, the real-time feedback supplies the current damage picture, enabling the LLM to detect rapid deterioration that may have occurred between cognitive cycles. Together, the two mechanisms establish a closed feedback loop that enables adaptive strategy revision when prior interventions prove insufficient.

\section{Experiments}
\label{sec:experiments}
\subsection{Experimental Setup}
\label{subsec:setup}

\subsubsection{Simulation environment}
We build upon the SOScheduler simulation platform~\cite{chen2024soscheduler}, which models wildfire dynamics on a $50 \times 50$ discretized grid ($200\,\text{m}$ per cell, corresponding to a $10\,\text{km} \times 10\,\text{km}$ operational area) to mimic real-world wildfire fighting scenarios. Fire propagation follows the stochastic cellular automaton with wind-driven directional spread described in Section~\ref{subsubsec:env_model}. Table~\ref{tab:sim_params} summarizes the key simulation parameters.
While the grid abstraction does not capture the full complexity of real terrain (e.g., elevation, fuel moisture content, spotting), it preserves the essential combinatorial structure of multi-UAV scheduling under uncertainty and has been validated against field-calibrated spread models in prior work~\cite{chen2024soscheduler}.

\subsubsection{WUI scenario configuration}
To evaluate infrastructure protection under realistic threats, we introduce a WUI scenario that augments the base environment with: (i)~one or more rectangular safety zones representing critical infrastructure (e.g., hospitals, power stations), each with an importance weight; (ii)~a time-varying wind field that induces directional fire spread; and (iii)~temporally staggered emergent wildfire events that create multi-front threats.

\subsubsection{Agent configuration}
The cognitive module uses GPT-4~\cite{achiam2023gpt} as the reasoning backbone, accessed via API with structured JSON output parsing. With the hyperparameters listed therein, the theoretical amplification bound (Proposition~\ref{prop:bounded}) evaluates to $C_{\max} = (1 + 2 \times 1) \times (1 + (1+1.0) \times 0.5) = 6$, ensuring that the cognitive layer amplifies any cell's utility by at most sixfold.
The decoding temperature is set to $0.1$ across all experiments to minimize output variability while preserving the model's ability to distinguish between closely ranked alternatives.
\rev{Each cognitive cycle consumes approximately 2800 input tokens and 250 output tokens in total, and the measured API cost recorded over a full episode of three cycles is approximately \$0.0285.}
All hyperparameters are empirically tuned on a held-out development scenario and then fixed across all reported experiments.

\rev{\paragraph{Cognitive module inputs and outputs}
\rdel{Each cognitive cycle issues two sequential inference requests with distinct roles, as formalized in Section~\ref{subsec:think}. The first request receives the STMR descriptions $\{T_{t,e}\}$ of all active incidents, the fleet status $\mathcal{U}_{\mathrm{status}}$, the domain-knowledge prompt $\mathcal{K}_{\mathrm{LTM}}$, and, once the \emph{Reflect} stage is active, the STM buffer $\mathcal{K}_{\mathrm{STM}}$ together with a real-time zone-status summary. It returns the index $e_t^\star$ of the incident to prioritize and an urgency coefficient $\beta_t^{\mathrm{LLM}} \in [0, \beta_{\max}]$. The second request receives the selected incident together with the positions, remaining suppressant, and current assignments of the fleet, and returns the subset $\mathcal{U}_{\mathrm{assign}}$ of tactical UAVs to redirect, whose cardinality is capped at $k = \lfloor r \cdot N \rfloor$.} \rrev{As formalized in Section~\ref{subsec:think}, each cognitive cycle issues two sequential requests: the first takes the STMR descriptions, fleet status, $\mathcal{K}_{\mathrm{LTM}}$ and, once \emph{Reflect} is active, the STM buffer with a real-time zone-status summary, and returns $(e_t^\star, \beta_t^{\mathrm{LLM}})$; the second takes the selected incident and the fleet state and returns the subset $\mathcal{U}_{\mathrm{assign}}$, capped at $k = \lfloor r \cdot N \rfloor$.} Both requests exchange structured JSON payloads, and responses that fail schema validation are discarded so that the cycle falls back to unmodulated scheduling.}

\rev{\subsubsection{Computing environment}
All experiments run on a single laptop-class platform equipped with an Apple M1~Pro processor and 16\,GB of unified memory. The simulator, the Bayesian belief update, the scheduler, and the STMR encoder execute on the CPU only, without hardware acceleration. The software stack is Python~3.11 with NumPy~2.2, SciPy~1.15, and NetworkX~3.4, and the cognitive module reaches the language model through the OpenAI Python client (version~0.27) targeting an OpenAI-compatible API endpoint. \rdel{The language model itself is not deployed locally, so no model weights are stored or executed on this machine and the platform imposes no accelerator-memory requirement for language-model inference.}\rrev{The language model is accessed remotely (Section~\ref{sec:overview}), so the platform imposes no accelerator-memory requirement.} This laptop-class footprint is consistent with the lightweight edge design of the scheduling backbone~\cite{chen2024soscheduler}, which likewise reports execution on a laptop-class ground station, and serves as a proxy for assessing the edge-side computational footprint of the framework.}

\begin{table}[!t]
  \centering
  \caption{Experimental Configuration}
  \label{tab:sim_params}
  \setlength{\tabcolsep}{4pt}
  \scriptsize
  \begin{tabular}{lll}
  \toprule
  \textbf{Parameter} & \textbf{Symbol} & \textbf{Value} \\
  \midrule
  \multicolumn{3}{l}{\textit{Simulation}} \\
  Grid size & $D \times D$ & $50 \times 50$ \\
  Cell resolution (m) & --- & 200 \\
  Planning horizon & $T$ & 100 \\
  Sensing radius (cells) & $r_s$ & 3 \\
  Measurement accuracy & $\rho$ & 0.957 \\
  Suppressant capacity (units) & $\mathcal{Q}_k$ & 16 \\
  Suppression radius (cells) & $r_o$ & 1 \\
  \addlinespace
  \multicolumn{3}{l}{\textit{WUI Configuration}} \\
  Tactical UAV count & $N$ & 14 \\
  Fire spread rate (steps) & $\Delta t$ & 5 \\
  Emergent fires & --- & 2 \\
  \addlinespace
  \multicolumn{3}{l}{\textit{P--T--A--R Modules}} \\
  Zone-urgency base weight & $w_{\mathrm{base}}$ & 2 \\
  Max zone importance & $\omega_{\max}$ & 1 \\
  Max semantic bias & $\beta_{\max}$ & 1.0 \\
  Gaussian bandwidth (cells) & $\sigma_b$ & 5 \\
  Modulation gain factor & $\gamma$ & 0.5 \\
  UAV assignment ratio & $r$ & 0.3 \\
  Dispatch timeout (steps) & $\tau_{\mathrm{timeout}}$ & 30 \\
  Min activation step & $t_{\mathrm{min}}$ & 20 \\
  Cooldown interval (steps) & $\Delta_{\mathrm{cool}}$ & 12 \\
  \rev{Max cognitive cycles} & $n_{\max}$ & 3 \\
  Threat proximity (cells) & $d_{\mathrm{threat}}$ & 8 \\
  \bottomrule
  \end{tabular}
\end{table}

\subsubsection{Evaluation metrics}
We report four metrics.
(i)~Fire Coverage Ratio (FCR $\uparrow$): fraction of active fire cells observed by at least one UAV, averaged over all time steps.
(ii)~Fire Expansion Ratio (FER $\downarrow$): relative growth of the non-healthy cell count, $\mathrm{FER} = |\mathcal{D}_T| / |\mathcal{D}_0| - 1$, where $\mathcal{D}_t = \{i : x_{t,i} \neq \text{Healthy}\}$.
(iii)~Critical Fire Coverage Ratio (CFCR $\uparrow$): fraction of active fire cells within safety zone footprints observed by at least one UAV, averaged over all time steps.
(iv)~Critical Fire Expansion Ratio (CFER $\downarrow$): net increase of non-healthy cells within the safety zone normalized by zone area, $\mathrm{CFER} = (|\mathcal{D}_T \cap \mathcal{A}| - |\mathcal{D}_0 \cap \mathcal{A}|) / |\mathcal{A}|$, where $\mathcal{A}$ is the safety zone footprint.
CFCR and CFER directly measure the system's ability to protect critical infrastructure. All results are reported as mean$\pm$std over 10 independent seeds.

\subsubsection{Baselines}
We compare against three methods:
(i)~SOScheduler~\cite{chen2024soscheduler}, a representative probabilistic graph-based scheduler without cognitive modules.
(ii)~DDRL~\cite{haksar2018distributed}, a distributed deep reinforcement learning framework for multi-UAV wildfire suppression \rev{based on a multi-agent deep Q-network, in which each UAV maps a local uncertainty map to a movement direction}, representing the learning-based paradigm.
(iii)~HEUR~\cite{haksar2020control}, a two-stage heuristic that dispatches agents to fire centers and routes them along fire fronts, representing the rule-based paradigm.
\rev{SOScheduler is re-implemented within our simulation platform with identical observation interfaces and kinematic constraints, and serves as the primary baseline throughout all experiments. For DDRL and HEUR we adopt the results reported in~\cite{chen2024soscheduler}, which evaluates both \rdel{methods }on the same simulator and benchmark configuration\rdel{ used here}. \rdel{These two baselines}\rrev{They} appear only in the regression validation scenario\rrev{ (Figs.~\ref{fig:phase1_fcr_fer_spd}--\ref{fig:phase1_fcr_fer_firenum}, where the SOScheduler values are likewise taken from~\cite{chen2024soscheduler})}, as neither provides a native mechanism for zone-aware prioritization\rdel{. In the regression-validation figures (Figs.~\ref{fig:phase1_fcr_fer_spd}--\ref{fig:phase1_fcr_fer_firenum}) we likewise report the SOScheduler values from~\cite{chen2024soscheduler} alongside HEUR and DDRL under the same reference configuration}. A paired comparison between CogScheduler and our own re-implementation of SOScheduler, run under matched conditions across multiple seeds, is given separately in Fig.~\ref{fig:phase1_paired}.}
For ablation studies, we additionally compare against SOS+ZoneUrg (SOScheduler with zone-urgency scoring only, no LLM), which isolates the \emph{Perceive} module's contribution.

\subsection{Overall Performance}
\label{subsec:overall}

We evaluate CogScheduler against the baselines introduced in Section~\ref{subsec:setup} along two complementary dimensions: (i)~regression validation in the standard scenario without WUI elements, and (ii)~infrastructure protection under the safety-critical WUI scenario.

\subsubsection{Regression validation}
\begin{figure}[!t]
  \centering
  \includegraphics[width=\columnwidth]{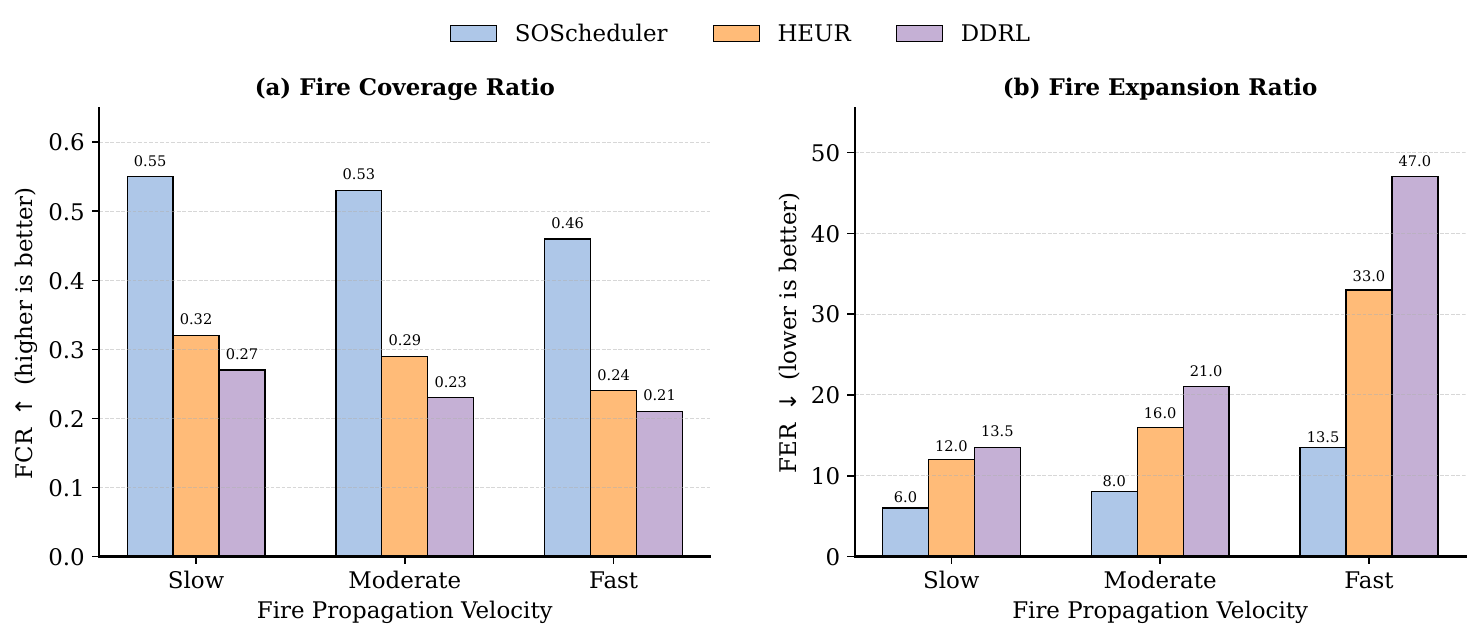}
  \caption{\rev{Regression validation reference values from~\cite{chen2024soscheduler}: FCR and FER vs.\ fire propagation velocity for SOScheduler, HEUR, and DDRL.}}
  \label{fig:phase1_fcr_fer_spd}
\end{figure}

\begin{figure}[!t]
  \centering
  \includegraphics[width=\columnwidth]{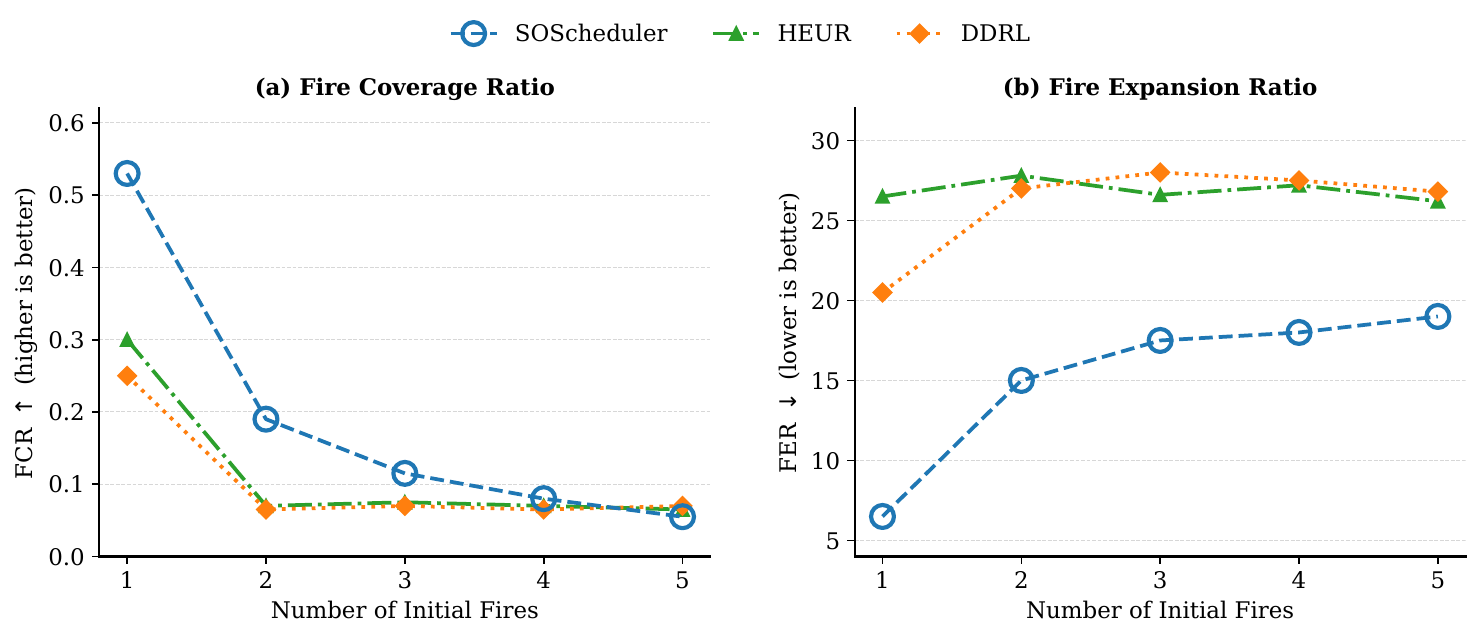}
  \caption{\rev{Regression validation reference values from~\cite{chen2024soscheduler}: FCR and FER vs.\ initial fire count for SOScheduler, HEUR, and DDRL.}}
  \label{fig:phase1_fcr_fer_firenum}
\end{figure}

\rev{We first evaluate CogScheduler in the standard SOScheduler scenario (no safety zones, no emergent wildfires, no wind), in which none of the three trigger conditions of Section~\ref{sssec:smart_trigger} can be satisfied, so the cognitive layer never fires and both methods execute the same underlying scheduler. Figs.~\ref{fig:phase1_fcr_fer_spd}--\ref{fig:phase1_fcr_fer_firenum} report the FCR and FER values for SOScheduler, HEUR, and DDRL from~\cite{chen2024soscheduler} across fire propagation velocities (slow, moderate, fast) and initial fire counts (1--5). SOScheduler substantially outperforms HEUR ($1.7$--$2.2\times$ higher FCR) and DDRL ($2.0$--$4.0\times$ lower FER), validating the scheduling backbone.}
\rev{To directly quantify the zero-regression claim on our own platform, we additionally ran CogScheduler and SOScheduler under the same seven conditions (three velocities, five fire counts, one shared) for $n=10$ independent seeds each. Because neither arm's trigger conditions are ever satisfied in this scenario, both execute the identical code path for a given seed. Consequently every per-seed FCR/FER value, and hence the per-condition mean and standard deviation, is byte-identical between the two arms, not merely close. As shown in Fig.~\ref{fig:phase1_paired}, the paired difference is exactly zero for both FCR and FER in every condition and every seed ($\max|\Delta\mathrm{FCR}| = \max|\Delta\mathrm{FER}| = 0$ over all 70 paired seed-condition combinations), while the seed-to-seed standard deviation is nonzero in every condition (e.g., $\mathrm{FCR} = 0.454\pm0.102$ at moderate speed), confirming that the observed invariance is a mechanistic consequence of the trigger condition rather than an absence of stochasticity in the simulation. Because a paired difference of exactly zero renders a significance test degenerate, we report the exact equality directly rather than a $p$-value.}

\rev{
\begin{figure}[!t]
  \centering
  \includegraphics[width=\columnwidth]{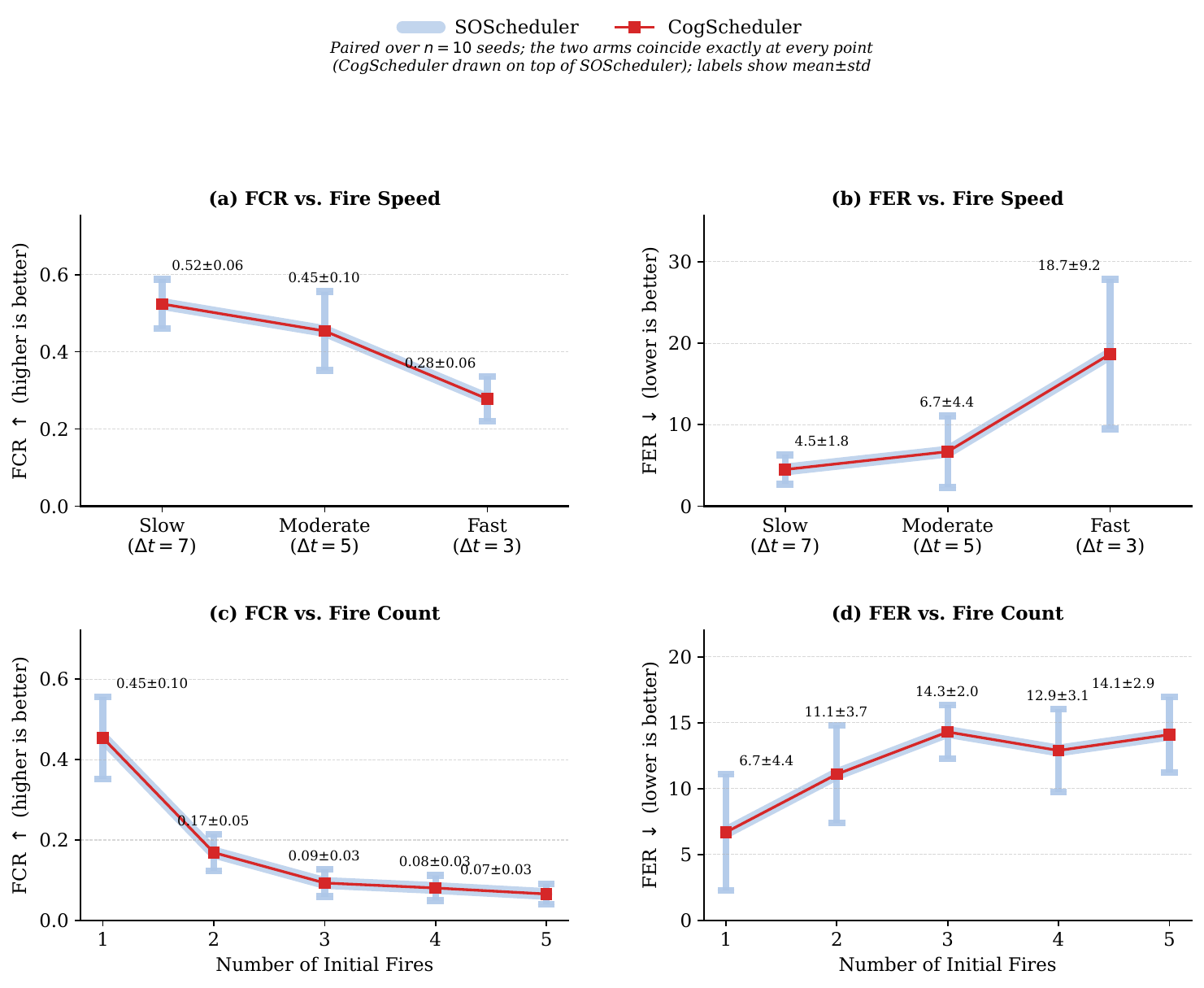}
  \caption{Paired regression validation on our own platform. (a)/(b)~FCR/FER vs.\ fire propagation velocity. (c)/(d)~FCR/FER vs.\ initial fire count. Both arms have expert LLM disabled. \rdel{With no emergent wildfire events the cognitive trigger (Section~\ref{sssec:smart_trigger}) never fires, so the two arms execute the same code path under $n{=}10$ independent seeds and their values coincide exactly at every point.}\rrev{The cognitive trigger never fires in this scenario (Section~\ref{sssec:smart_trigger}), so the two arms coincide exactly at every point over $n{=}10$ seeds.} CogScheduler (thin line, markers) is drawn on top of SOScheduler (thick band, $\pm 1$~std error bars) for visibility. Labels report mean$\pm$std, identical for both arms.}
  \label{fig:phase1_paired}
\end{figure}
}

\subsubsection{WUI scenario}
\begin{figure}[!t]
  \centering
  \includegraphics[width=\columnwidth]{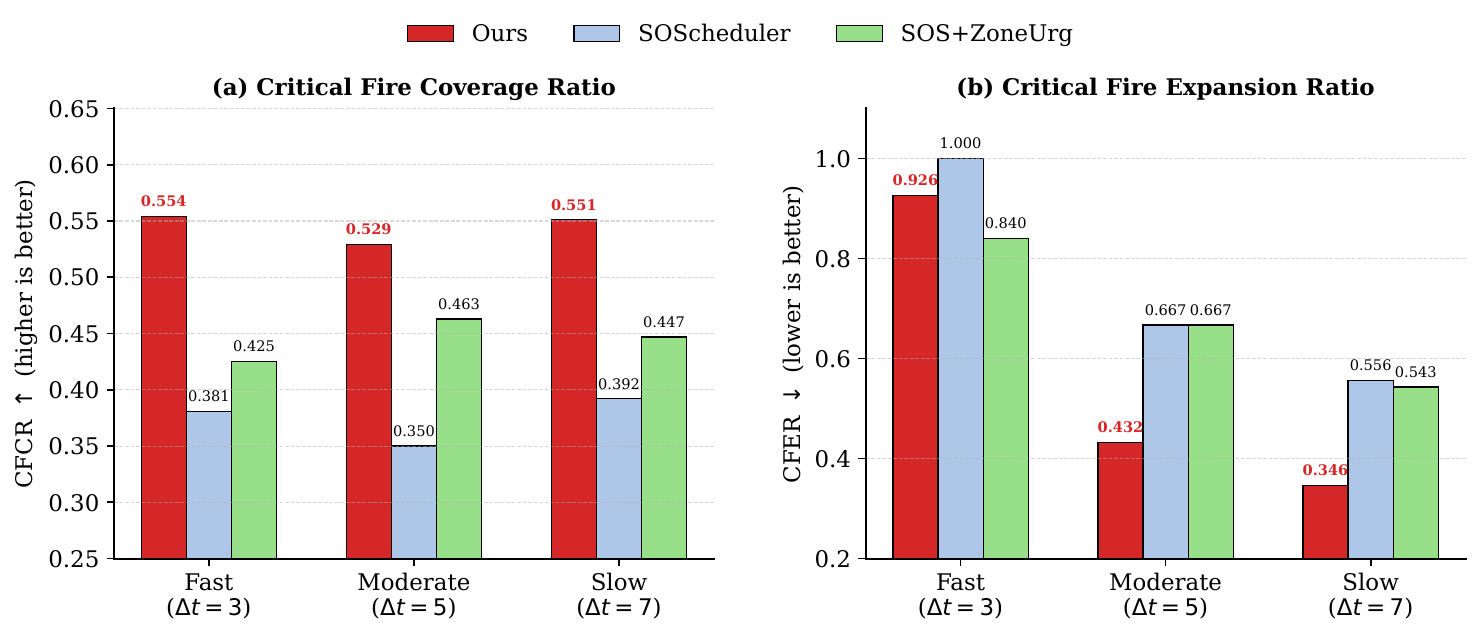}
  \caption{WUI safety-critical performance across fire spread rates. (a)~CFCR (higher is better). (b)~CFER (lower is better).}
  \label{fig:phase2_cfcr_cfer}
\end{figure}

We activate the full WUI configuration, which engages all cognitive modules. The expanded fire area results in lower absolute FCR values across all methods.
We compare CogScheduler, SOScheduler, and SOS+ZoneUrg across three fire spread rates, fast ($\Delta t{=}3$), moderate ($\Delta t{=}5$), and slow ($\Delta t{=}7$).
Results are summarized in Table~\ref{tab:phase2} and Fig.~\ref{fig:phase2_cfcr_cfer}. CogScheduler achieves the best CFCR across all spread rates and the best CFER at moderate and slow rates. At moderate speed, CogScheduler improves CFCR by $51.1\%$ and reduces CFER by $35.2\%$ relative to SOScheduler. Under fast spread, SOScheduler suffers complete zone damage with CFER~$= 1.000\pm0.000$, indicating deterministic failure without zone-aware mechanisms.
Zone-urgency scoring alone yields negligible CFER improvement at moderate and slow speeds, $0$--$2.3\%$, while the LLM cognitive layer contributes the dominant gain of $35.2$--$38.3\%$ CFER reduction over SOS+ZoneUrg. Under fast spread, SOS+ZoneUrg achieves the best CFER of $0.840$ by concentrating resources locally, while CogScheduler retains the best CFCR of $0.554$, reflecting a coverage-vs-containment trade-off that diminishes as fire speed decreases.
\rev{This trade-off is predicted by the trigger calibration rather than being an unexplained anomaly. As derived in Section~\ref{sssec:smart_trigger}, $d_{\mathrm{threat}}=8$ cells is calibrated at the nominal spread rate $\Delta t=5$ and is not re-tuned per condition, so at $\Delta t=3$ the same activation distance grants only $21$ steps of lead time against the $33$ the dispatch window requires. The cognitive layer therefore still redirects UAVs toward the zone-adjacent incident, which is why CFCR remains highest, but they can no longer arrive early enough to contain it, which is why CFER is not. The boundary of the guarantee and the boundary of the performance advantage coincide, and re-calibrating $d_{\mathrm{threat}}$ per spread rate is the natural remedy, which we have not attempted here.}
CogScheduler achieves comparable or better FCR than SOScheduler across all speeds, with a modest FER increase at fast spread, $44.4$ for CogScheduler vs.\ $38.8$ for SOScheduler, an acceptable trade-off from deliberate reallocation toward safety-zone protection.

\begin{table}[!t]
  \centering
  \caption{WUI scenario results. Best values in \textbf{bold}. SOS+ZU denotes SOS+ZoneUrg. Mean$\pm$std over 10 seeds.}
  \label{tab:phase2}
  \setlength{\tabcolsep}{2pt}
  \scriptsize
  \begin{tabular}{ll cccc}
  \toprule
  \textbf{Speed} & \textbf{Method} & \textbf{CFCR}$\uparrow$ & \textbf{CFER}$\downarrow$ & \textbf{FCR}$\uparrow$ & \textbf{FER}$\downarrow$ \\
  \midrule
  \multirow{3}{*}{Fast}
    & Ours        & $\mathbf{0.554}{\pm}0.028$ & $0.926{\pm}0.037$ & $\mathbf{0.086}{\pm}0.004$ & $44.4{\pm}1.2$ \\
    & SOS+ZU      & $0.425{\pm}0.031$ & $\mathbf{0.840}{\pm}0.042$ & $0.086{\pm}0.004$ & $\mathbf{37.2}{\pm}1.0$ \\
    & SOSched.    & $0.381{\pm}0.023$ & $1.000{\pm}0.000$ & $0.086{\pm}0.003$ & $38.8{\pm}0.9$ \\
    \midrule
  \multirow{3}{*}{Mod.}
    & Ours        & $\mathbf{0.529}{\pm}0.032$ & $\mathbf{0.432}{\pm}0.029$ & $\mathbf{0.129}{\pm}0.005$ & $17.4{\pm}0.8$ \\
    & SOS+ZU      & $0.463{\pm}0.027$ & $0.667{\pm}0.038$ & $0.122{\pm}0.005$ & $21.8{\pm}1.1$ \\
    & SOSched.    & $0.350{\pm}0.019$ & $0.667{\pm}0.041$ & $0.092{\pm}0.004$ & $\mathbf{17.5}{\pm}0.7$ \\
  \midrule
  \multirow{3}{*}{Slow}
    & Ours        & $\mathbf{0.551}{\pm}0.030$ & $\mathbf{0.346}{\pm}0.026$ & $\mathbf{0.145}{\pm}0.005$ & $13.6{\pm}0.6$ \\
    & SOS+ZU      & $0.447{\pm}0.033$ & $0.543{\pm}0.031$ & $0.128{\pm}0.005$ & $12.4{\pm}0.6$ \\
    & SOSched.    & $0.392{\pm}0.022$ & $0.556{\pm}0.035$ & $0.112{\pm}0.004$ & $\mathbf{11.8}{\pm}0.5$ \\
  \bottomrule
  \end{tabular}
\end{table}

\subsection{System Robustness}
\label{subsec:robustness}

We evaluate CogScheduler's robustness under varying UAV fleet size, emergent wildfire count, LLM backbone choice, and computational overhead. All experiments use the WUI scenario with a single safety zone and wind-driven fire dynamics.

\subsubsection{Impact of UAV fleet size}

\begin{figure}[!t]
\centering
\includegraphics[width=\linewidth]{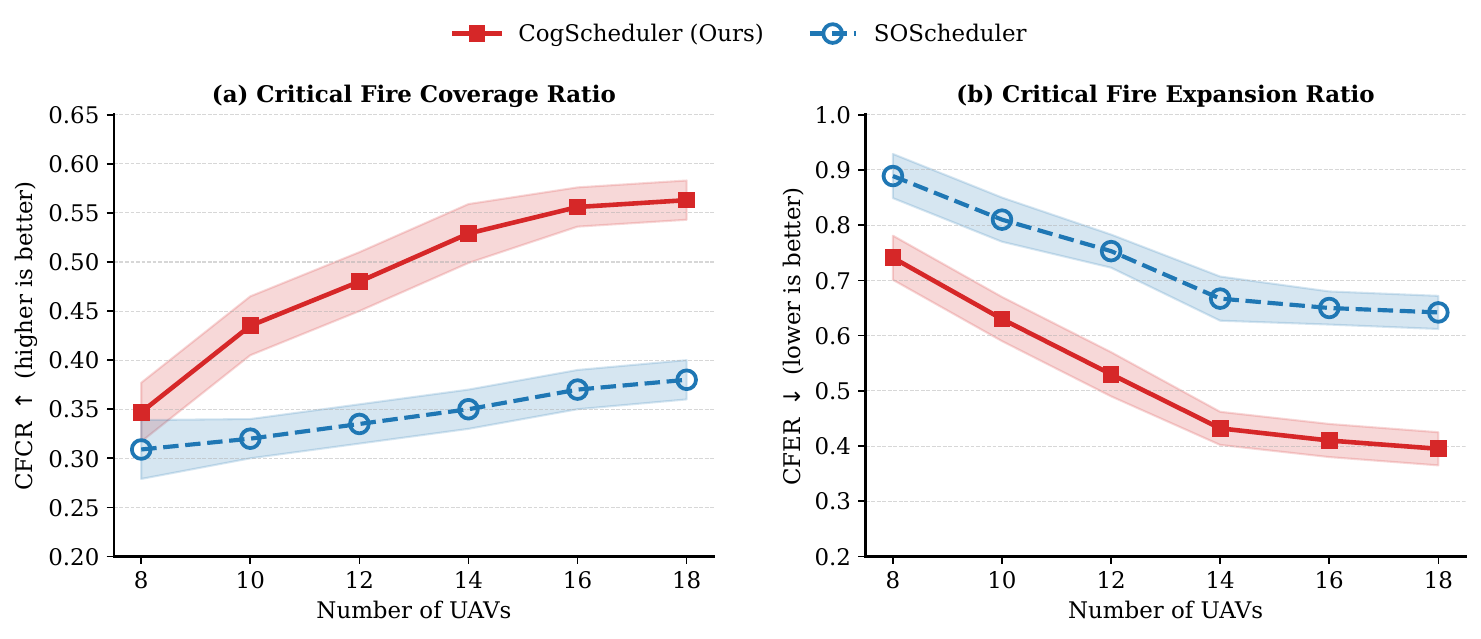}
\caption{CFCR and CFER vs.\ tactical fleet size $N$.}
\label{fig:robust_uav}
\end{figure}

We sweep the tactical fleet size $N$ from 8 to 18. As shown in Fig.~\ref{fig:robust_uav}, CogScheduler consistently outperforms SOScheduler, achieving an average CFCR improvement of $+40.2\%$ and CFER reduction of $-29.8\%$. The performance gap widens with fleet size (CFCR advantage from $+12.3\%$ at 8~UAVs to $+48.2\%$ at 18~UAVs), suggesting that the cognitive layer benefits disproportionately from additional capacity by directing extra resources toward safety-critical tasks.

\subsubsection{Impact of emergent wildfire count}

\begin{figure}[!t]
\centering
\includegraphics[width=\linewidth]{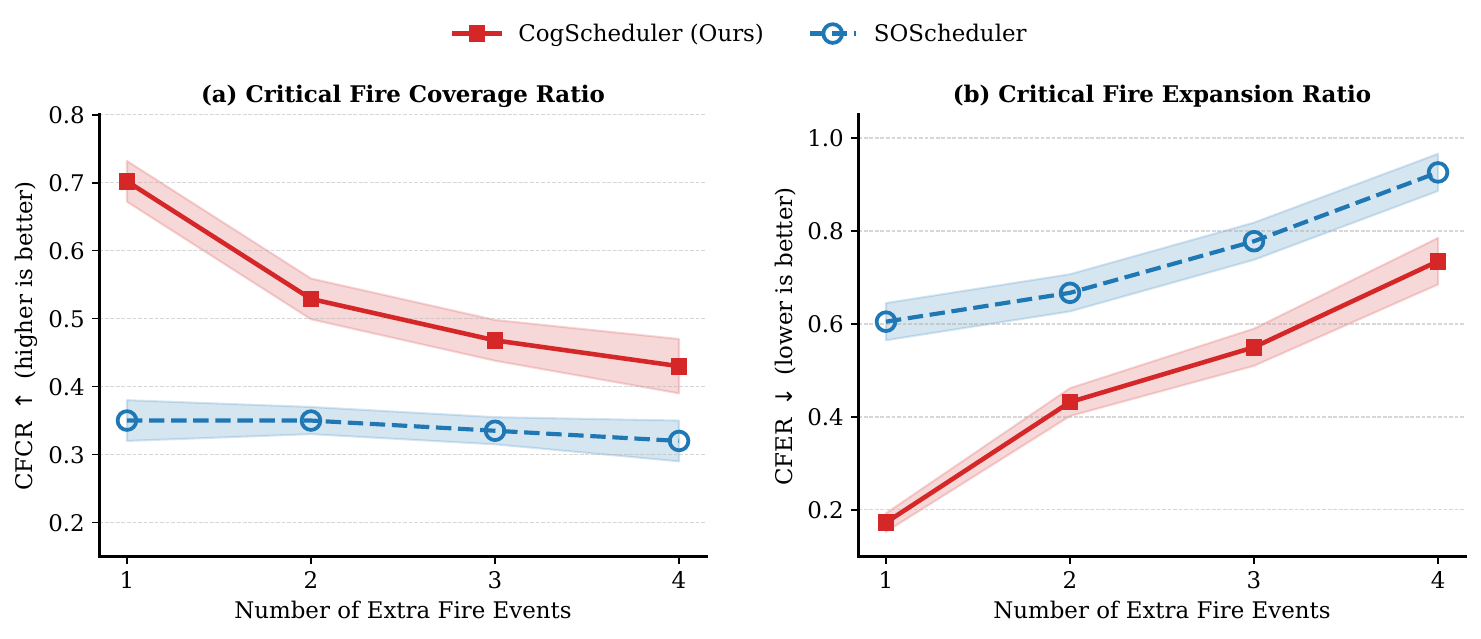}
\caption{CFCR and CFER vs.\ number of concurrent emergent wildfire events.}
\label{fig:robust_fire}
\end{figure}

We sweep the number of concurrent emergent wildfire events from 1 to 4. As shown in Fig.~\ref{fig:robust_fire}, CogScheduler maintains a substantial advantage across all conditions. With a single event, it improves CFCR by $100.6\%$, from $0.350$ to $0.702$, and reduces CFER by $71.4\%$, from $0.605$ to $0.173$. With 4~simultaneous events, it still maintains $+34.4\%$ CFCR advantage and $-20.6\%$ CFER reduction, demonstrating graceful degradation under increasing threat complexity.

\subsubsection{LLM backbone robustness}
\label{sssec:llm_backbone}
\begin{figure}[!t]
\centering
\includegraphics[width=\columnwidth]{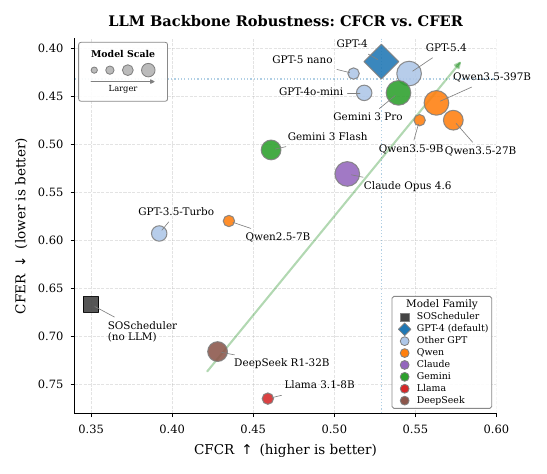}
\caption{LLM backbone robustness: CFCR vs.\ CFER. Marker size encodes model scale, color encodes family. Dashed lines mark GPT-4 performance.}
\label{fig:llm_backbone}
\end{figure}

We evaluate 14 LLMs spanning six families (GPT, Gemini, Claude, Qwen, Llama, DeepSeek), scales ($<\!10$B to $>$100B), and paradigms (chat, reasoning, instruction-tuned) on the same WUI scenario.\rrev{ The STMR prompt and the output schema are held fixed. No prompt is iterated per backbone. Only the API endpoint changes.}
As shown in Fig.~\ref{fig:llm_backbone}, 10 of 14 backbones achieve CFCR~$\geq 0.459$ and CFER~$\leq 0.531$, substantially outperforming SOScheduler (CFCR~$=0.350$, CFER~$=0.667$). \rev{The high-performing backbones collapse onto two tight operating points rather than spreading continuously: GPT-4, GPT-5.4, GPT-4o-mini, GPT-5~nano and Gemini~3~Pro converge to CFCR~$\approx 0.53$, CFER~$\approx 0.43$, while the three Qwen3.5 variants (9B, 27B, 397B) converge to CFCR~$\approx 0.56$, CFER~$\approx 0.47$. This clustering across three model families is consistent with the structured STMR prompt reducing the effective decision space.} Notably, GPT-5~nano ($<$15B) achieves near-parity with GPT-4\rev{, and Qwen3.5-9B is indistinguishable from Qwen3.5-397B}. \rev{The remaining four backbones (GPT-3.5-Turbo, Qwen2.5-7B, DeepSeek~R1-32B, Llama~3.1-8B) fall outside this band, and their outputs are less well calibrated within the same schema: Llama~3.1-8B returns $\beta^{\mathrm{LLM}} = 0$ on its first cognitive cycle and GPT-3.5-Turbo returns $0.50$ on both, against $0.75$--$1.00$ for the within-band backbones.}\rdel{ Taken together, these results indicate that scheduling performance is governed by how reliably a backbone populates the bounded output schema rather than by parameter count within the range we evaluate.}

\subsubsection{Computational overhead}
\label{sssec:overhead}
Table~\ref{tab:overhead} decomposes the wall-clock runtime for each P-T-A-R configuration. 
\rev{The SOScheduler baseline completes in $232.4$\,s at a per-step scheduler latency of $1.21$\,s. The full CogScheduler completes in $330.5$\,s, an increase of $98.1$\,s over the 100-step episode. Two distinct costs contribute to that increase. Zone-urgency scoring and utility modulation raise the per-step scheduler latency by $9.9\%$, from $1.21$\,s to $1.33$\,s, which over 100 steps accounts for approximately $12$\,s; the remaining approximately $86$\,s is the three API round-trips. We note that the present implementation issues the API requests synchronously, so the reported totals contain the full round-trip and are therefore an upper bound on the cost of the cognitive layer rather than an estimate of it.}

\rev{The interface itself does not require synchronous invocation. Because the CC-UAV emits only bounded priority signals and never low-level commands, the utility landscape $\tilde{u}_i$ is well defined at every step, and a late or missing response leaves the previous modulation in place through the graceful-degradation path of Section~\ref{subsec:think}. An asynchronous deployment is therefore admissible without modifying the scheduler, although we have not implemented one and report no figures for it. The worst-case cognitive cycle takes $79.5$\,s measured end to end, covering JSON serialization, network transit through the API gateway, remote queueing, and inference. Since these components cannot be separated at the client side, this figure too is a conservative upper bound on the reasoning cost itself. The per-cycle cost varies substantially across the configurations of Table~\ref{tab:overhead}. Part of this is payload growth within an episode, since a later cycle enumerates every incident detected so far and therefore carries a strictly larger candidate set than an earlier one, and part is queueing at the API gateway, which we do not control and which varies between runs. We report the worst case rather than an average for this reason.}

\begin{figure}[!htbp]
\centering
\includegraphics[width=\linewidth]{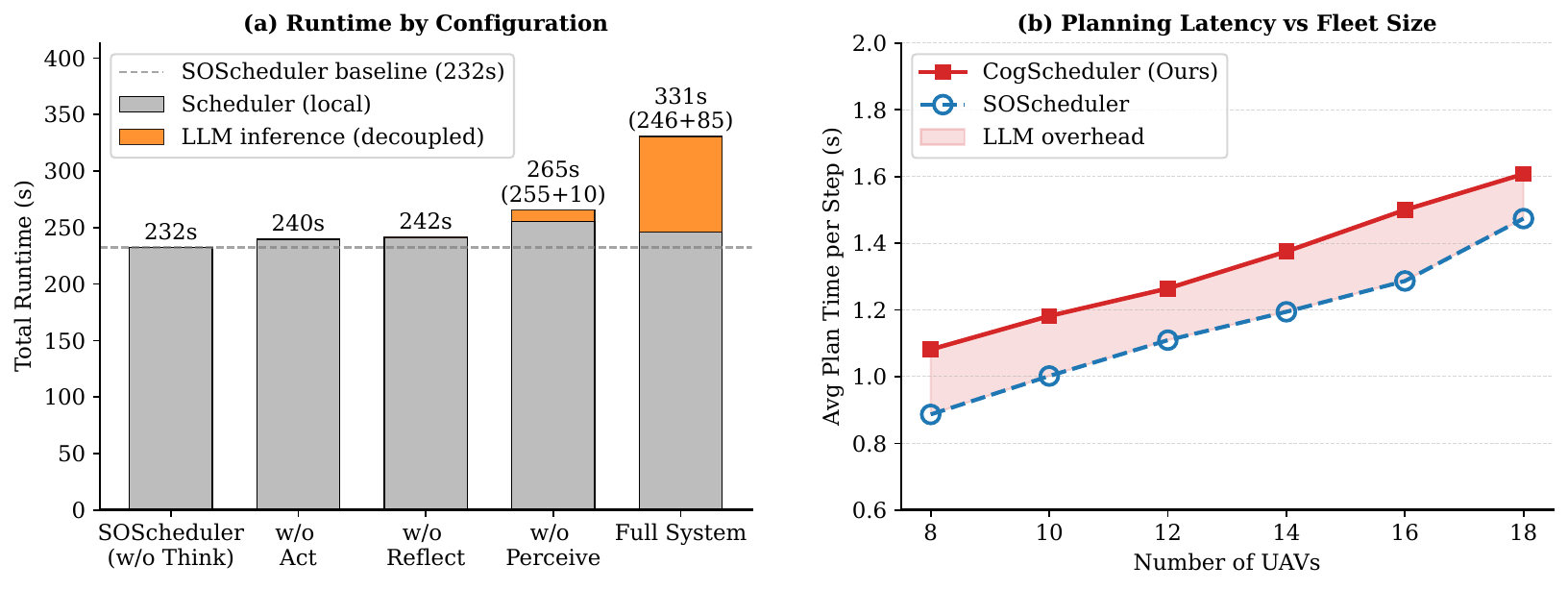}
\caption{Computational overhead. (a)~Total runtime decomposed into local computation (gray) and \rev{API round-trip} (orange). (b)~Per-step \rev{local} latency vs.\ fleet size.}
\label{fig:overhead}
\end{figure}

Fig.~\ref{fig:overhead}(b) shows per-step planning time vs.\ tactical fleet size ($N = 8$--$18$). Both methods scale linearly. \rev{The added per-step cost of zone-urgency scoring and utility modulation remains approximately constant at $0.13$--$0.21$\,s, a $9$--$22\%$ additive local cost independent of fleet size, confirming that cognitive augmentation does not alter the scheduling algorithm's computational complexity. The API round-trips are not part of this per-step figure, since they are incurred only on the three cognitive cycles rather than at every planning step.}

\begin{table}[!t]
\centering
\caption{Runtime by agent module, in seconds. \rev{Total includes the synchronous API round-trips; Sched and P95 are the mean and 95th-percentile per-step scheduler latency and exclude them. LLM Peak is the worst single-cycle round-trip. Cycles counts cognitive cycles, two inference requests each.}}
\label{tab:overhead}
\setlength{\tabcolsep}{4pt}
\footnotesize
\begin{tabular}{l r r r r c}
\toprule
\textbf{Config} & \textbf{Total} & \textbf{Sched} & \textbf{P95} & \textbf{LLM Peak} & \rev{\textbf{Cycles}} \\
\midrule
w/o Think             & 232.4 & 1.21 & 1.27 & ---  & 0 \\
w/o Act               & 239.7 & 1.31 & 1.31 & 2.1  & 3 \\
w/o Reflect           & 241.6 & 1.29 & 1.29 & 7.0  & 1 \\
w/o Perceive          & 265.3 & 1.38 & 1.38 & 12.7 & 3 \\
Full (Ours)    & 330.5 & 1.33 & 1.33 & 79.5 & 3 \\
\bottomrule
\end{tabular}
\end{table}

\subsection{Ablation Study}
\label{subsec:ablation}

\subsubsection{Cognitive payload and STMR encoding}
\label{sssec:ablation_payload}
We design a deceptive WUI scenario with two concurrent fires. Fire~A is a small wind-driven fire approaching the safety zone, while Fire~B is large but wind-neutral at a comparable distance. The correct strategy is to prioritize Fire~A, making fire size alone misleading. Starting from the full configuration, we selectively remove one component at a time.

As summarized in Table~\ref{tab:ablation}(a), the full configuration achieves the best CFER of $0.420\pm0.027$, compared with $0.543$ for the No~LLM baseline.
Removing wind topology $R^{\mathrm{topo}}_{\mathrm{wind}}$ causes the LLM to incorrectly select Fire~B, increasing CFER by $11.7\%$, indicating that wind-related topological cues are essential for correct threat assessment under directional spread dynamics.
Removing safety zone context $\mathcal{C}_{\mathrm{infra}}$ or domain knowledge $\mathcal{K}_{\mathrm{domain}}$ produces identical degradation, both at $+44.0\%$ CFER. In both cases the LLM correctly identifies Fire~A but cannot calibrate urgency relative to the safety zone, highlighting that explicit firefighting decision principles, rather than the LLM's general-purpose reasoning alone, are necessary for robust prioritization under uncertainty.
Removing UAV fleet status $\mathcal{U}_{\mathrm{status}}$ yields the worst LLM-enabled performance at $+58.8\%$ CFER, as the model cannot reason about agent positioning for effective dispatch.
Notably, three ablated configurations, w/o~$\mathcal{C}_{\mathrm{infra}}$, w/o~$\mathcal{U}_{\mathrm{status}}$, and w/o~$\mathcal{K}_{\mathrm{domain}}$, perform worse than the No~LLM baseline despite correct fire selection, revealing that an incompletely informed cognitive module can be more detrimental than no intervention at all.
\rev{The incorrect selections reported above occur only under an ablated cognitive payload. To examine the deployed (full) configuration, we additionally ran it over $n=10$ independent seeds and recorded the LLM's selected incident in each trial: it selected Fire~A (the correct incident) in all 10 trials. We report this as no incorrect selection observed in \rdel{this limited set of }ten trials, \rdel{and }not as \rdel{a rate of zero. Ten trials do not establish a zero or operationally negligible failure rate}\rrev{a zero failure rate}: the $95\%$ Wilson upper bound for $0/10$ is approximately $28\%$, \rdel{so a failure rate of that magnitude remains consistent with what we observed, }and estimating the rate reliably would require substantially \rdel{larger repeated sampling than we report here}\rrev{more trials}. What the comparison does establish is narrower\rdel{, namely that}\rrev{:} the incorrect selections above are attributable to the specific components removed rather than being reproduced by the full configuration on the same scenario.}

Table~\ref{tab:ablation}(b) further decomposes the STMR encoding into semantic $R^{\mathrm{sem}}$, topological $R^{\mathrm{topo}}$, and metric $R^{\mathrm{metric}}$ dimensions. Removing $R^{\mathrm{sem}}$ or $R^{\mathrm{topo}}$ each cause $+11.7\%$ CFER degradation with incorrect fire selection, though with distinct failure modes. Without semantics the LLM selects Fire~B with reduced confidence, $\beta_{\mathrm{llm}}{=}0.80$, whereas without topology it commits the same error with full confidence, $\beta_{\mathrm{llm}}{=}0.90$. Removing $R^{\mathrm{metric}}$ produces no measurable change, as the LLM compensates via topological labels that embed coarse distance information. The observed hierarchy $R^{\mathrm{sem}} \approx R^{\mathrm{topo}} \gg R^{\mathrm{metric}}$ suggests that encoding effort should prioritize interpretive frameworks and spatial relations over raw numerical measurements.

\begin{table*}[!htbp]
\centering
\caption{Ablation study on cognitive payload composition. Part~(a): component-level. Part~(b): STMR dimensions.\textsuperscript{$\ast$}}
\label{tab:ablation}
\begin{tabular}{l c c r c r c c}
\toprule
\textbf{Configuration} & \textbf{Fire} & \textbf{CFCR}~$\uparrow$ & \textbf{$\Delta$\%} & \textbf{CFER}~$\downarrow$ & \textbf{$\Delta$\%} & \textbf{FCR}~$\uparrow$ & \textbf{FER}~$\downarrow$ \\
\midrule
Full (Ours) & A & $\mathbf{0.471}\pm0.024$ & --- & $\mathbf{0.420}\pm0.027$ & --- & $\mathbf{0.452}\pm0.018$ & $\mathbf{13.9}\pm1.2$ \\
\midrule
\multicolumn{8}{l}{\textit{(a) Component-level ablation}} \\
w/o $R^{\mathrm{topo}}_{\mathrm{wind}}$ & B$^{\dagger}$ & $0.449\pm0.031$ & $-4.7$ & $0.469\pm0.034$ & $+11.7$ & $0.437\pm0.023$ & $\mathbf{13.9}\pm1.4$ \\
w/o $\mathcal{C}_{\mathrm{infra}}$ & A & $0.417\pm0.029$ & $-11.5$ & $0.605\pm0.036$ & $+44.0$ & $0.421\pm0.021$ & $16.0\pm1.7$ \\
w/o $\mathcal{U}_{\mathrm{status}}$ & A & $0.428\pm0.034$ & $-9.1$ & $0.667\pm0.041$ & $+58.8$ & $0.415\pm0.027$ & $15.9\pm1.9$ \\
w/o $\mathcal{K}_{\mathrm{domain}}$ & A & $0.417\pm0.032$ & $-11.5$ & $0.605\pm0.039$ & $+44.0$ & $0.418\pm0.023$ & $16.0\pm1.6$ \\
\midrule
\multicolumn{8}{l}{\textit{(b) STMR dimension ablation}} \\
w/o $R^{\mathrm{sem}}$ & B$^{\dagger}$ & $0.449\pm0.028$ & $-4.7$ & $0.469\pm0.032$ & $+11.7$ & $0.442\pm0.021$ & $\mathbf{13.9}\pm1.3$ \\
w/o $R^{\mathrm{topo}}$ & B$^{\dagger}$ & $0.449\pm0.030$ & $-4.7$ & $0.469\pm0.035$ & $+11.7$ & $0.440\pm0.022$ & $14.3\pm1.5$ \\
w/o $R^{\mathrm{metric}}$ & A & $\mathbf{0.471}\pm0.025$ & $0.0$ & $\mathbf{0.420}\pm0.028$ & $0.0$ & $0.450\pm0.019$ & $14.3\pm1.3$ \\
\midrule
w/o LLM & --- & $0.390\pm0.027$ & $-17.2$ & $0.543\pm0.031$ & $+29.3$ & $0.385\pm0.020$ & $29.1\pm2.4$ \\
\bottomrule
\multicolumn{8}{l}{\footnotesize \textsuperscript{$\ast$}\textit{Fire}: LLM's selected event; $\dagger$\,=\,incorrect selection. $\Delta$\%: relative to Full. Mean$\pm$std over 10 seeds.}
\end{tabular}
\end{table*}

\subsubsection{Cognitive agent architecture}
\label{sssec:ablation_agent}
The previous experiment evaluates \emph{what information} the LLM receives. This study examines \emph{how the system architecture} processes the LLM's decisions via subtractive ablation on the Perceive--Think--Act--Reflect cycle. We employ a temporally staggered scenario (Fire~A at $t{=}25$, wind-driven; Fire~B at $t{=}40$, large decoy) that exercises event-driven re-triggering and memory-informed re-assessment.

Results are summarized in Table~\ref{tab:agent_ablation}. The full configuration achieves the best performance (CFCR~$= 0.529$, CFER~$= 0.432$), and every ablation degrades both metrics.
Removing \textit{Think} (LLM reasoning) produces the largest CFER degradation, $+54.4\%$. Without high-level reasoning, UAVs revert to purely reactive suppression and fail to anticipate wind-driven threats, confirming cognitive assessment as the primary contributor to safety-zone protection.
Removing \textit{Perceive} (zone-urgency scoring) increases CFER by $37.3\%$. The LLM still selects correctly but the scheduler lacks spatial bias near the zone boundary.
Removing \textit{Act} (score modulation and dispatch) degrades CFER by $31.5\%$ and causes the largest CFCR drop of $25.9\%$, exceeding w/o~Think at $12.5\%$. This counterintuitive result arises because the cognitive module still triggers and selects a priority fire, but the dispatcher routes a single UAV to the target without score enhancement, effectively wasting one agent's suppression capacity while reducing the fleet available for global coverage. This ``brain without hands'' pathology confirms that reasoning without proper actuation can be counterproductive.
Removing \textit{Reflect} (re-trigger and STM) increases CFER by $25.7\%$, as the system cannot re-engage when Fire~B appears at $t{=}40$.
The capability hierarchy is metric-dependent. On CFER, $\text{Think} > \text{Perceive} > \text{Act} > \text{Reflect}$. On CFCR, Act causes the largest drop.

\begin{table*}[!htbp]
  \centering
  \caption{Agent architecture ablation mapped to the Perceive--Think--Act--Reflect cycle. Each row removes one capability from the full configuration. $\Delta$\% is relative to Full. Mean${\pm}$std over 10 seeds.}
  \label{tab:agent_ablation}
  \begin{tabular}{l l c r c r}
  \toprule
  \textbf{Configuration} & \textbf{Removed capability} & \textbf{CFCR}~$\uparrow$ & $\boldsymbol{\Delta}$\textbf{\%} & \textbf{CFER}~$\downarrow$ & $\boldsymbol{\Delta}$\textbf{\%} \\
  \midrule
  Full (Ours)  & ---                         & $\mathbf{0.529}{\pm}0.024$ & ---      & $\mathbf{0.432}{\pm}0.031$ & ---      \\
  w/o Perceive & Zone-urgency scoring        & $0.472{\pm}0.031$          & $-10.8$  & $0.593{\pm}0.041$          & $+37.3$  \\
  w/o Think    & LLM reasoning               & $0.463{\pm}0.024$          & $-12.5$  & $0.667{\pm}0.041$          & $+54.4$  \\
  w/o Act      & Score modulation \& dispatch & $0.392{\pm}0.031$          & $-25.9$  & $0.568{\pm}0.041$          & $+31.5$  \\
  w/o Reflect  & Re-trigger \& STM           & $0.470{\pm}0.031$          & $-11.2$  & $0.543{\pm}0.041$          & $+25.7$  \\
  \bottomrule
  \end{tabular}
\end{table*}

\rev{
\begin{figure}[!t]
\centering
\includegraphics[width=\columnwidth]{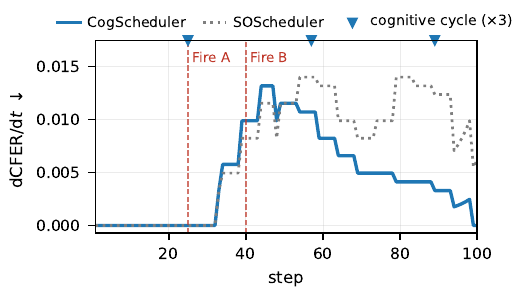}
\caption{Safety-zone damage rate over one episode of the staggered scenario.}
\label{fig:cycle_rate}
\end{figure}
}

\rev{Fig.~\ref{fig:cycle_rate} shows the corresponding per-step damage rate for a single episode. Both arms track each other until the first incident is engaged. From the second cognitive cycle onward the rate under CogScheduler declines monotonically toward zero, while the backbone continues to oscillate between $0.006$ and $0.014$ for the remainder of the episode. This is the mechanism behind the w/o~Reflect degradation: the value of re-triggering is not a single larger correction but a rate that keeps being pushed down at each subsequent cycle. \rdel{Consistent with Section~\ref{sssec:smart_trigger}, the three markers are the whole budget, so the figure shows a loop that terminates because its budget and its triggering conditions are exhausted, not because a fixed point has been reached.}}

\subsubsection{\rev{Operator-level isolation: bounded multiplicative versus additive modulation}}
\label{sssec:bound_invert}
\rev{Proposition~\ref{prop:bounded} bounds the score ratio, but the experiments above do not isolate what that bound contributes to execution when the language model is wrong. We therefore hold the backbone, the cognitive payload, and the incident selected by the model all fixed, and vary only the modulation operator of~\eqref{eq:priority_reweight}. The scenario is a ranking-inversion instance in which a decoy and the true threat fall within the same local planning window and the LLM is induced to select the decoy, so that both arms act on an identical erroneous semantic choice. Its geometry differs from both the payload-ablation scenario of Section~\ref{sssec:ablation_payload} and the WUI benchmark of Section~\ref{subsec:overall}, being constructed so that the two incidents compete within one planning horizon. Absolute metric values are therefore not comparable across those experiments, and only the within-table contrast between the two operators is meaningful.}

\rev{Table~\ref{tab:operator} reports the outcome. Measured with zone-urgency disabled so that $\tilde{u}_i = u_i^{\mathrm{SOS}}$, the multiplicative operator attains an amplification ratio of $1.95$--$1.975$ across three seeds, against the value of $2$ predicted a priori by $1+(1+\beta_{\max})\gamma$, and keeps $\arg\max$ on the zone-adjacent incident. The additive operator, driven by the same Gaussian kernel and the same LLM output, produces ratios of $6.8{\times}10^{3}$ to $1.3{\times}10^{4}$ and inverts $\arg\max$ onto the decoy.}

\rev{Because the two arms share a seed, we report the comparison as paired rather than as two independent samples. The multiplicative operator is better on every metric in every seed except for two ties on CFER, and all four differences are significant under a two-sided exact Wilcoxon signed-rank test. The $95\%$ paired intervals are $[+0.31,+0.62]$ for CFCR and $[-0.07,-0.01]$ for CFER. The CFER difference is worth noting: at $-0.042$ it is smaller than either marginal standard deviation, so it is not resolvable from the two distributions taken separately and only the pairing identifies it.}

\rev{We read this as a statement about scale rather than about the merits of additive blending in general. Because $B_i$ is added irrespective of the magnitude of $\tilde{u}_i$, cells with negligible base utility that fall inside the Gaussian blob are promoted to approximately $B_i$, so the operator overwrites the scheduler's ranking instead of re-weighting it. The measured ratios quantify precisely this dependence on the run-time utility scale. The global metrics corroborate this reading: FER rises from $8.96$ to $13.59$ and FCR falls from $0.264$ to $0.177$, so the additive arm loses containment fleet-wide rather than merely misallocating effort near the safety zone. Holding an additive operator inside a comparable envelope would require estimating that scale at deployment time, which is exactly the estimate the multiplicative form does not need. We therefore present this experiment as a targeted failure-mode stress test of the bound, not as a general comparison of blending operators.}

\begin{table}[!t]
\centering
\caption{Multiplicative versus additive modulation.\textsuperscript{$\ast$}}
\label{tab:operator}
\setlength{\tabcolsep}{3pt}
\scriptsize
\begin{tabular}{l c c r c}
\toprule
 & \textbf{Multiplicative} & \textbf{Additive} & \multicolumn{2}{c}{\textbf{Paired}} \\
\cmidrule(l){4-5}
 & $\tilde{u}_i(1{+}B_i)$ (ours) & $\tilde{u}_i + B_i$ & $\Delta$ & $p$ \\
\midrule
Predicted bound & $2$, a priori & none & --- & --- \\
Measured ratio & $1.95$--$1.975$ & $6.8{\times}10^{3}$--$1.3{\times}10^{4}$ & --- & --- \\
$\arg\max$ after trigger & zone-adjacent & decoy & --- & --- \\
\midrule
CFCR $\uparrow$ & $\mathbf{0.639}{\pm}0.220$ & $0.177{\pm}0.050$ & $+0.463$ & $0.002$ \\
CFER $\downarrow$ & $\mathbf{0.338}{\pm}0.080$ & $0.380{\pm}0.075$ & $-0.042$ & $0.008$ \\
FCR $\uparrow$ & $\mathbf{0.264}{\pm}0.039$ & $0.177{\pm}0.019$ & $+0.087$ & $0.002$ \\
FER $\downarrow$ & $\mathbf{8.96}{\pm}2.37$ & $13.59{\pm}2.56$ & $-4.63$ & $0.002$ \\
\bottomrule
\multicolumn{5}{p{0.95\linewidth}}{\scriptsize \textsuperscript{$\ast$}Backbone, cognitive payload and selected incident (the decoy, i.e.\ an incorrect selection) are identical in both arms; only the operator of~\eqref{eq:priority_reweight} differs. Ratio $\max_i u'_i/\tilde{u}_i$ measured with zone-urgency disabled ($\tilde{u}_i = u_i^{\mathrm{SOS}}$) over $n=3$ seeds; metrics are mean$\pm$std over $n=10$ paired seeds. $\Delta$: paired difference, multiplicative minus additive; $p$: two-sided exact Wilcoxon signed-rank, tied pairs excluded. Confidence intervals are in the text.}
\end{tabular}
\end{table}

\rev{\paragraph{Attribution of the observed gains}
Taken together, the ablations isolate the framework's contribution from the backbone's. Three observations are relevant. First, the scheduling substrate alone is insufficient: SOS+ZoneUrg, which retains the \emph{Perceive} module but no language model, attains the same CFER as SOScheduler at moderate spread (Table~\ref{tab:phase2}). Second, and conversely, the language model alone is also insufficient. \rdel{In Table~\ref{tab:ablation} the}\rrev{The} configurations w/o~$\mathcal{C}_{\mathrm{infra}}$, w/o~$\mathcal{U}_{\mathrm{status}}$, and w/o~$\mathcal{K}_{\mathrm{domain}}$ \rdel{all invoke the same backbone and all }select the correct incident, yet each \rdel{performs worse than the w/o~LLM baseline}\rrev{exceeds the w/o~LLM CFER} ($0.605$, $0.667$, $0.605$ versus $0.543$\rdel{ CFER}) because \rdel{the framework supplies an incomplete payload}\rrev{the payload is incomplete}\rdel{. In Table~\ref{tab:agent_ablation}, w/o~Act keeps the cognitive layer fully active but removes score modulation and dispatch, and its CFCR of $0.392$ is below the w/o~Think value of $0.463$}\rrev{, and w/o~Act has a lower CFCR than w/o~Think ($0.392$ versus $0.463$)}, i.e., reasoning without actuation is worse than no reasoning at all. Third, in Section~\ref{sssec:bound_invert} the backbone, the payload, and the selected incident are all held fixed and only the modulation operator is changed, which moves CFCR from $0.639$ to $0.177$. The language model is therefore a necessary component whose usefulness is determined by the surrounding framework.}

\section{\rev{Discussion and Limitations}}
\label{sec:discussion}

\rev{Regarding generalizability, the evidence we can offer is mechanism-level rather than cross-domain. The cognitive layer requires no particular reasoning backbone (14 models, six families, Section~\ref{sssec:llm_backbone}) and retains its advantage over the backbone scheduler across fleet sizes $N=8$--$18$ and one to four concurrent incidents, degrading gracefully as threat multiplicity grows (Section~\ref{subsec:robustness}). The propagation model enters only through stochastic state transitions on a discretized grid, so substituting a higher-fidelity simulator would affect the transition kernel and the belief-prediction model rather than the scheduling objective or the cognitive interface, although we have not verified this by substitution. What has not been established is transfer beyond this setting: all results use a single safety zone, one simulator family, and no hardware in the loop, and the limitations below delimit the conditions under which we expect the present design to hold. The same abstraction, namely semantically informed priority modulation over a multi-agent scheduling backbone, also suggests applications to post-fire investigation, coordinated firefighting with ground crews, and post-disaster search and rescue, although each requires domain-specific validation that this paper does not provide.}

Several limitations suggest directions for future work.
(i)~\textit{Deployment and communication.} The cloud-based LLM API introduces latency and a connectivity dependency, and observations are exchanged once per planning step over a reliable, delay-free channel, so radio propagation, packet loss, and bandwidth contention are not modeled. \rev{On-device small language models and a characterization of scheduling quality under intermittent connectivity are natural next steps.}
(ii)~\textit{Simulation fidelity and scenario coverage.} \rev{The grid-based simulator omits terrain elevation, fuel moisture, and spotting effects; coupling with a higher-fidelity cellular-automaton simulator~\cite{kim2025fire, xia2025pytorchfire, lopez2024fire} or with hardware in the loop remains future work.} Experiments also use a single safety zone, and although the architecture supports several with independent weights, multi-zone resource contention needs dedicated validation.
(iii)~\textit{LLM non-determinism.} Low-temperature decoding and structured output constraints reduce but do not eliminate output variability. Formally bounding the decision variance of foundation models in safety-critical loops remains an open challenge.
(iv)~\textit{Actuation and memory.} The single-focus Gaussian modulation may bottleneck under three or more concurrent threats, and the flat short-term memory could benefit from attention-based retrieval for longer episodes.
\rev{(v)~\textit{Centralized coordination.} The CC-UAV concentrates belief fusion, scheduling, and cognitive reasoning in one coordination role inherited from the backbone. The role can be re-hosted on a ground station or a backup platform, but the present design offers no automatic failover and no guarantee against adversarial compromise, so distributed belief consensus and resilient commander election remain open.}

\section{Conclusions}
\label{sec:conclusions}
\rev{This paper presents CogScheduler, a neuro-symbolic multi-UAV scheduling framework in which an LLM-in-the-loop cognitive agent provides strategic oversight to a mathematical scheduler across a schema-constrained interface, with STMR as its incident representation, and through a bounded utility modulation. \rdel{The P-T-A-R cycle is the organizing scaffold of that interaction, not the methodological claim.} In safety-critical WUI scenarios the framework improves CFCR by up to $51.1\%$ and reduces CFER by $35.2\%$ relative to SOScheduler, remains behaviorally equivalent to the backbone when cognitive triggers are absent, and retains its advantage across 14 LLM backbones spanning six model families. The ablations further show that an incompletely informed cognitive agent can perform below the no-intervention baseline, so complete situational awareness is a prerequisite for safe LLM-in-the-loop control rather than a refinement of it.} More broadly, CogScheduler points toward hybrid autonomous systems in which numerical optimization handles high-frequency reactive control while foundation models provide low-frequency, semantically grounded strategic oversight, mirroring the dual-process architecture of human cognition.

\appendices
\section{Notation}
\label{app:notation}
\rev{Table~\ref{tab:notation} summarizes the mathematical notation used throughout the paper, grouped by the module in which each symbol is introduced, together with a pointer to its first appearance. Fixed hyperparameter values are listed separately in Table~\ref{tab:sim_params} and are not repeated here.}

\begin{table}[!t]
\centering
\caption{Notation used throughout the paper.}
\label{tab:notation}
\setlength{\tabcolsep}{2pt}
\scriptsize
\begin{tabular}{p{0.17\linewidth} p{0.60\linewidth} p{0.14\linewidth}}
\toprule
\textbf{Symbol} & \textbf{Description} & \textbf{Ref.} \\
\midrule
\multicolumn{3}{l}{\textit{Environment and fire state}} \\
$\mathcal{G}$, $D$ & discretized $D\times D$ terrain grid & \S\ref{subsubsec:env_model} \\
$x_{t,i}$, $\{H,F,B\}$ & latent state of cell $i$ at step $t$ (healthy/on-fire/burnt) & \S\ref{subsubsec:env_model} \\
$\alpha$, $p_f$ & base ignition and fire-persistence probability & \eqref{eq:fire_spread_iso} \\
$\mathbf{W}_t$, $\Delta t$ & wind field and propagation-update interval & \eqref{eq:fire_spread_wind} \\
\addlinespace
\multicolumn{3}{l}{\textit{Belief and perception}} \\
$b(x^t)$ & belief over environment state $x^t$ & \eqref{eq:belief} \\
$y_t^i$, $\mathcal{Y}$ & observation of cell $i$ at step $t$, observation set & \eqref{eq:obs_set} \\
$\rho$, $r_s$ & measurement accuracy and sensing radius & \eqref{eq:measure_model} \\
$\lambda_i$ & perception-confidence weight of cell $i$ & \eqref{eq:confidence} \\
$\bar{S}_i$, $\bar{O}_i$ & normalized sensing gain and operation (suppression) gain of cell $i$ & \eqref{eq:entropy}, \eqref{eq:suppression_gain} \\
\addlinespace
\multicolumn{3}{l}{\textit{Scheduling utility}} \\
$u_i^{\mathrm{SOS}}$ & backbone scheduling utility of cell $i$~\cite{chen2024soscheduler} & \eqref{eq:sos_utility} \\
$\mathcal{Z}^{\mathrm{gate}}(i)$ & fire-gated zone-urgency activation of cell $i$ & \eqref{eq:fire_gate} \\
$\tilde{u}_i$ & zone-urgency-modulated utility of cell $i$ & \eqref{eq:utility_zone} \\
$\mathcal{M}(\cdot)$, $u'_i$ & cognitive modulation operator and its output & \eqref{eq:modulation} \\
$C_{\max}$ & theoretical amplification bound (Proposition~\ref{prop:bounded}) & \eqref{eq:cmax} \\
\addlinespace
\multicolumn{3}{l}{\textit{UAV fleet and dispatch}} \\
$U_{\mathrm{cog}}$, $u_k$ & cognitive commander UAV (CC-UAV) and tactical UAV $k$ & \S\ref{sec:overview} \\
$N$, $\mathcal{Q}_k$, $r_o$ & tactical fleet size, suppressant capacity, suppression radius & Table~\ref{tab:sim_params} \\
$\mathcal{U}_{\mathrm{assign}}$, $r$ & UAV subset redirected by the cognitive layer, assignment ratio & \eqref{eq:llm_assign} \\
\addlinespace
\multicolumn{3}{l}{\textit{Cognitive layer (Perceive--Think)}} \\
$T_{t,e}$ & STMR tuple for incident $e$ at step $t$ & \eqref{eq:stmr_tuple} \\
$R^{\mathrm{sem}}$, $R^{\mathrm{topo}}$, $R^{\mathrm{metric}}$ & semantic, topological, and metric STMR dimensions & \eqref{eq:stmr_tuple} \\
$\mathcal{C}_{\mathrm{infra}}$, $\mathcal{K}_{\mathrm{LTM}}$, $\mathcal{U}_{\mathrm{status}}$ & safety-zone context, domain-knowledge prompt, fleet-status summary & \S\ref{subsec:think} \\
$e_t^\star$, $\beta_t^{\mathrm{LLM}}$ & LLM-selected incident and urgency coefficient & \S\ref{subsec:think}, \eqref{eq:llm_bias} \\
\addlinespace
\multicolumn{3}{l}{\textit{Bounded modulation and re-assessment}} \\
$B_i$, $c_t^\star$ & Gaussian semantic bias of cell $i$ and its blob center & \eqref{eq:beta_blob} \\
$\gamma$, $\sigma_b$, $\beta_{\max}$ & modulation gain, Gaussian bandwidth, max semantic bias & Table~\ref{tab:sim_params} \\
$\mathcal{K}_{\mathrm{STM}}$ & short-term-memory buffer & \S\ref{subsec:reflect} \\
$d_{\mathrm{threat}}$, $\tau_{\mathrm{timeout}}$ & zone-threat trigger threshold, dispatch timeout & \S\ref{sssec:smart_trigger} \\
$t_{\mathrm{min}}$, $\Delta_{\mathrm{cool}}$, $n_{\max}$ & minimum activation step, cooldown interval, max cognitive cycles & \S\ref{sssec:smart_trigger} \\
\bottomrule
\end{tabular}
\end{table}
\bibliographystyle{IEEEtran}
\bibliography{main.bib}

\makeatletter
\expandafter\patchcmd\csname\string\IEEEbiography\endcsname{plus 1fil}{}{}{}
\def\@IEEEBIOskipN{0.35\baselineskip}
\makeatother

\begin{IEEEbiography}[{\includegraphics[width=1in,height=1.25in,clip,keepaspectratio]{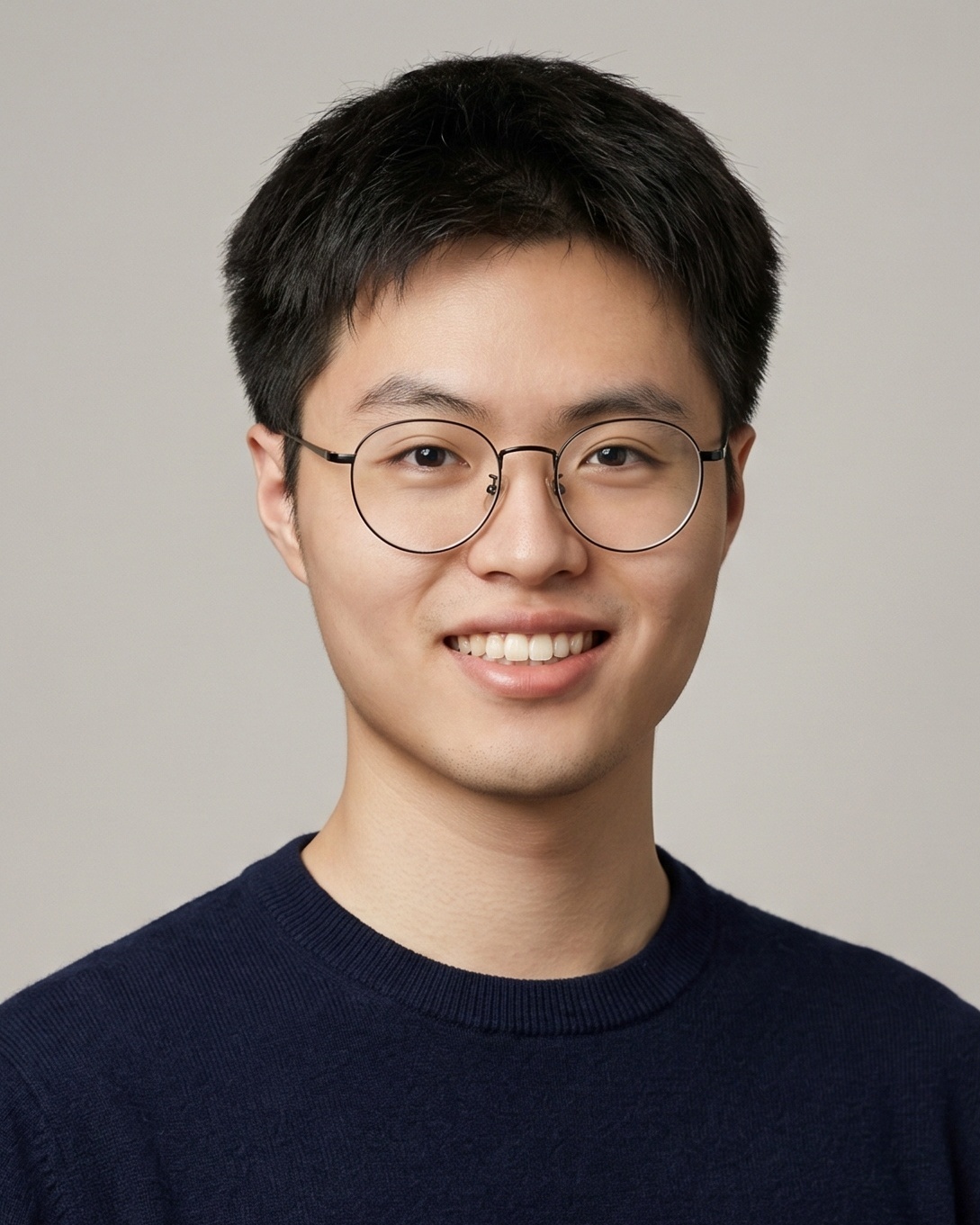}}]{Zhicong Sun}
received the Ph.D. degree from The Hong Kong Polytechnic University, the M.Eng. degree from Southern University of Science and Technology, and the B.Eng. degree from Harbin Institute of Technology.
He is currently a Postdoctoral Fellow at Nanyang Technological University, Singapore.
His research focuses on robotic spatiotemporal perception, reasoning, and safe action in dynamic and deformable environments, with a particular emphasis on applications in construction environments and emergency scenarios.
\end{IEEEbiography}

\begin{IEEEbiography}[{\includegraphics[width=1in,height=1.25in,clip,keepaspectratio]{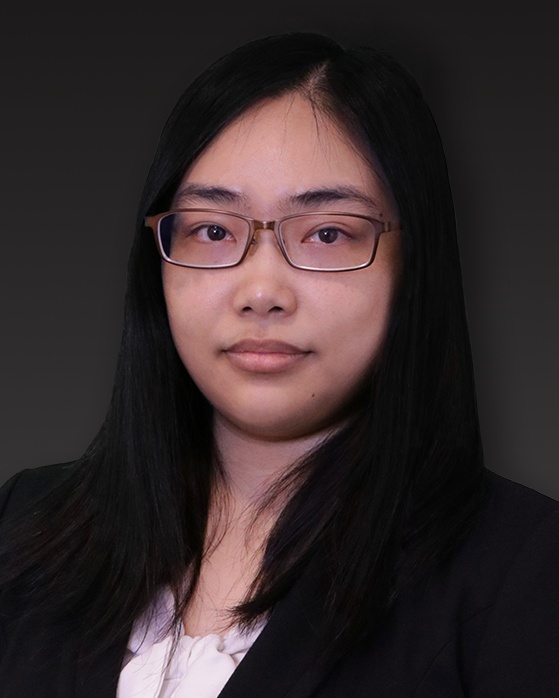}}]{Jacqueline T.Y. Lo}
received the Ph.D. and M.S. degrees from Stanford University and the B.S. degree from the University of Illinois at Urbana-Champaign, all in civil and environmental engineering.
She is an Assistant Professor with the Department of Civil and Environmental Engineering, The Hong Kong Polytechnic University.
Her research lies at the intersection of construction engineering and emerging technology and focuses on pedestrian and disaster control, with the aim of developing innovative solutions for managing risks.
\end{IEEEbiography}

\begin{IEEEbiography}[{\includegraphics[width=1in,height=1.25in,clip,keepaspectratio]{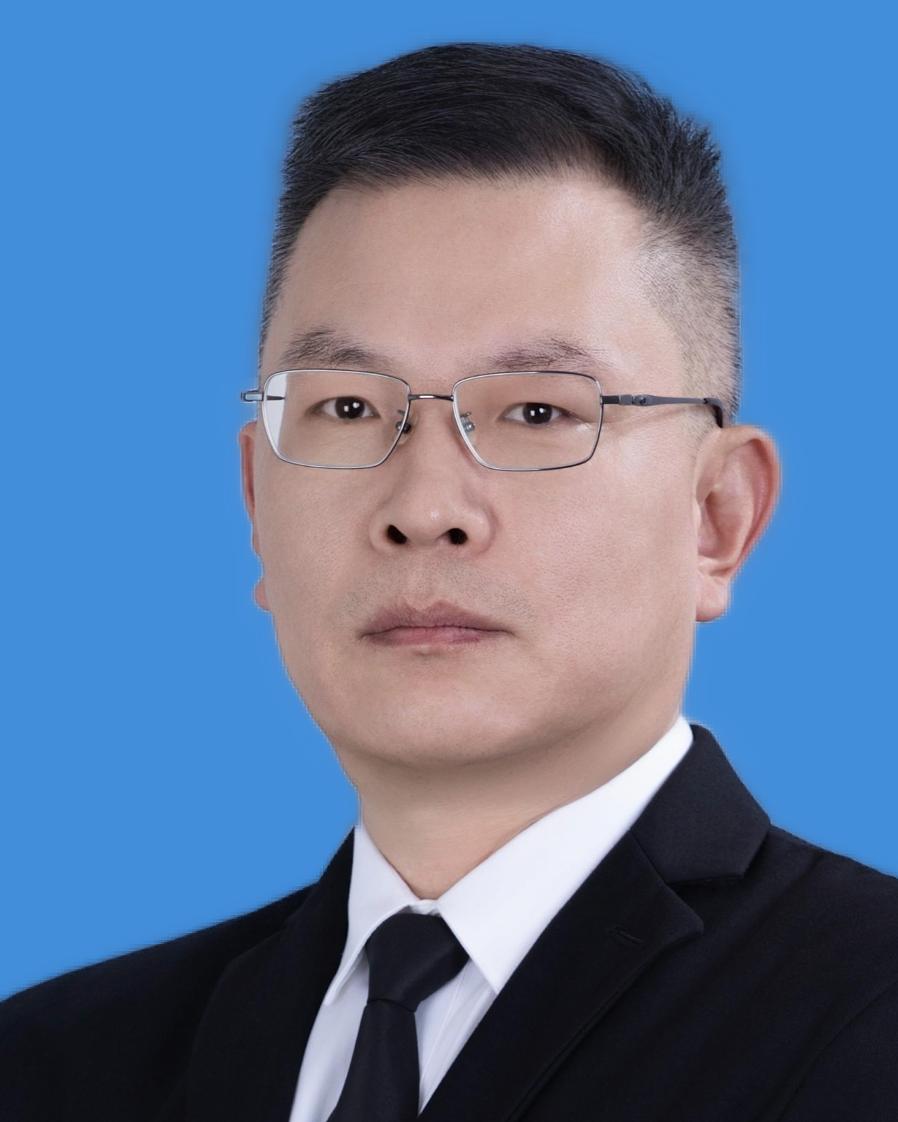}}]{Jinxing Hu}
received the Ph.D. degree from Peking University, Beijing, China, in 2003, with research focused on geographic information systems (GIS).
He is currently a Professor with the Shenzhen Institutes of Advanced Technology, Chinese Academy of Sciences (SIAT, CAS), Shenzhen, China.
His current research interests mainly include spatial intelligence, UAV intelligence, and emergency intelligent applications.
\end{IEEEbiography}

\end{document}